\documentclass[10pt,twocolumn,letterpaper]{article}

\usepackage[pagenumbers]{cvpr} 

\usepackage{cuted} 

\usepackage{currfile} 

\usepackage{caption} 

\usepackage{multirow}
\usepackage{colortbl}   
\usepackage{pifont}
\usepackage{lipsum}
\usepackage{xcolor}

\newcommand{\cmark}{\ding{51}}  
\newcommand{\xmark}{\ding{55}}  
\newcommand{\tit}[1]{\smallbreak\noindent\textbf{#1.}}
\newcommand{\tinytit}[1]{\noindent\textbf{#1.}}

\newcommand{\ours}{GeoZip\xspace}

\definecolor{OurColor}{HTML}{FDEEE1}
\definecolor{LightGray}{gray}{0.93}
\colorlet{MidRow}{gray!10!blue!5}

\newcommand{\geotgt}{\mathbf{F}}
\newcommand{\geotoks}{\mathbf{G}}
\newcommand{\gpred}{\mathcal{P}_\phi}
\newcommand{\geoteacher}{\mathcal{E}_{3D}}

\definecolor{cvprblue}{rgb}{0.21,0.49,0.74}
\usepackage[pagebackref,breaklinks,colorlinks,allcolors=cvprblue]{hyperref}

\title{Latent Geometry Compression for Spatially Intelligent Multimodal LLMs}

\author{
    Davide Caffagni$^{1,2}$ \quad
    Adrian Bulat$^1$ \quad 
    Alberto Baldrati$^1$ \quad 
    Ioannis Maniadis Metaxas$^1$ \quad \\
    Lorenzo Baraldi$^2$ \quad
    Marcella Cornia$^2$ \quad 
    Georgios Tzimiropoulos$^{1,3}$ \\
    \small $^1$Samsung AI Cambridge \quad $^2$ University of Modena and Reggio Emilia \quad $^3$Queen Mary University of London
}

\begin{document}
\maketitle
\begin{abstract}
Spatial intelligence remains a key weakness of Multimodal Large Language Models (MLLMs). Current solutions either couple the MLLM with a heavy 3D foundation model at inference, or supervise its visual tokens with frame-level geometric signals, such as camera poses or latent features. However, spatial questions typically require a holistic understanding of the scene that local supervision does not enforce. We introduce \textbf{\ours}, a framework that compresses the latent geometry of a 3D foundation model into a compact set of tokens that summarize the scene. These geometry tokens are read by a lightweight predictor trained to reconstruct cross-view features that a frozen 3D teacher extracts from all frames. Since both the teacher and the predictor are discarded after training, \ours needs neither 3D annotations nor a 3D encoder at inference. Applied to different MLLMs, \ours yields a family of state-of-the-art spatial understanding models: measured on the challenging VSI-Bench, \ours at the 2B parameter scale already outperforms all competing methods at comparable size and backbone, and surpasses or competes against models up to $4\times$ larger requiring heavy 3D encoders at inference time.
\end{abstract}
    
\section{Introduction}
\label{sec:intro}

\begin{figure}[t]
    \centering
    \includegraphics[width=.97\linewidth]{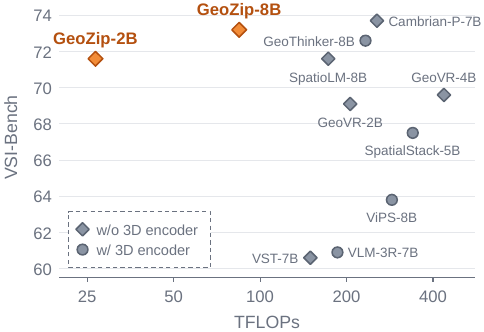}
    \vspace{-0.15cm}
    \caption{\textbf{Performance on VSI-Bench at different compute budgets.} \ours delivers state-of-the-art performance without a 3D encoder, while consuming a fraction of the TFLOPs. Notably, \ours-2B is competitive against larger models up to $4 \times$ its size.}
    \label{fig:teaser}
    \vspace{-0.55cm}
\end{figure}

Multimodal Large Language Models (MLLMs)~\cite{liu2024improved,comanici2025gemini2_5,singh2025gpt5,li2024llavaonevision,bai2025qwen2,bai2025qwen3,wang2025internvl35} are increasingly adopted as the reasoning core of embodied agents, where they are expected not only to recognize \textit{what} is in a scene, but also to understand \textit{where} things are, by estimating sizes and distances, keeping track of the observer's position, and reasoning about spatial relationships across viewpoints. Such visual spatial intelligence~\cite{yang2025thinking} remains a major weakness of current models: on dedicated benchmarks~\cite{yang2025thinking,wang2026mindcube,jia2026omnispatial,li2026viewspatial,yang2026mmsi,zhang2026flatland}, even frontier proprietary models~\cite{singh2025gpt5,comanici2025gemini2_5} greatly fall short against human performance. Prior analyses trace this gap back to the predominantly 2D and semantic nature of the visual representations and training data of MLLMs~\cite{tong2024eyes,tong2024cambrian,fu2024blink,elbanani2024probing}.
\\
A natural remedy is to borrow geometry from 3D foundation models~\cite{wang2025vggt,wang2025continuous,lin2026da3}, which recover camera poses, depth, and point maps from unposed images or video frames. Several works feed these features to the MLLM as a secondary stream~\cite{wu2025spatial,zheng2026learning,fan2026vlm,zhang2026spatialstack,zhao2025spacemind,li2026thinking}. 
However, each query requires a pass through a separate 3D encoder, which can have over a billion parameters and is particularly expensive to run on long frame sequences.
A complementary line of research leaves the architecture mostly unchanged at inference and acts on training instead, by scaling spatial instruction data~\cite{chen2024spatialvlm,zhang2026flatland,yang2026visual,yang2026cambrians,li2026spatialladder} or by adding geometric objectives, such as predicting camera poses and per-frame depth maps~\cite{wang2026learning,yang2026cambrianp}, reconstructing the visual input~\cite{wang2025ross3d}, or aligning visual tokens with the features of 3D foundation models~\cite{huang20253drs,lin2026beyond}, akin to representation alignment in visual generative models~\cite{yu2025repa,wu2026geometry}.
\\
We observe that these objectives share a common trait, namely that the geometric supervision is applied \textit{locally}. Camera supervision is defined frame by frame, while feature alignment and depth supervision match each visual token with its counterpart in the teacher latent space or in the depth space. Yet, spatial questions are rarely about a single view: estimating the size of a room or telling on which side of an object another one lies requires \textit{integrating} all observations into a coherent scene, which is precisely what 3D foundation models achieve through global attention across frames~\cite{wang2025vggt,lin2026da3}. Moreover, under causal attention, visual tokens from early frames cannot draw on later views, regardless of the supervision they receive. 

For this reason, we introduce \ours, a new approach for latent geometry compression that trains the MLLM to represent the geometry of a scene in a small set of tokens, \ie, the geometry tokens, dedicated to capturing relevant spatial cues from a scene. We place these tokens after the user query to grant them a global receptive field over the input, so that each can attend to every frame. During training, a lightweight geometry predictor receives only their hidden states and must reconstruct the dense features that a frozen 3D teacher~\cite{wang2025vggt} computes by attending across all frames. Instead of exploiting the teacher features for local, token-wise supervision~\cite{wang2026learning,huang20253drs,chen2026think}, we effectively treat them as a global target for a reconstruction objective. Since a feature map spanning thousands of tokens must be compressed into a relatively small token set (\eg, 128 tokens), this acts as an information bottleneck that compels the MLLM to build a holistic yet compact encoding of the scene geometry. As the target is computed from raw frames by a frozen model, \ours requires no explicit 3D annotations, and since both the geometry teacher and predictor are discarded after training, at inference it behaves as the original MLLM with a slightly longer input sequence. Crucially, the geometry tokens are not supervised with the next-token prediction objective during training~\cite{bigverdi2025perception,qin2026chain}. Rather, they are sent to the model as an input, like the video frames and the textual query. This enables processing the geometry tokens through a single pre-filling pass at inference time, avoiding any latency cost for extra auto-regressive generation steps.
\\
We apply \ours to different families of open-source MLLMs~\cite{bai2025qwen2,bai2025qwen3,wang2025internvl35}, achieving state-of-the-art results on the challenging VSI-Bench~\cite{yang2025thinking}, where models are asked to solve complex spatial understanding questions about videos. At the 2B parameter scale, \ours outscores previous methods at a comparable parameter size (cf. Fig.~\ref{fig:teaser}), and beats or remains competitive against models up to $4\times$ larger that rely on additional heavy 3D encoders at inference time. Although \ours is trained predominantly on video data, where learning from a cross-view encoder is most effective, we demonstrate that it is also robust on other benchmarks involving complex single-image and multi-image spatial reasoning questions~\cite{yang2025thinking,wang2026mindcube,jia2026omnispatial,yang2026mmsi,zhang2026flatland}. 

\section{Related Works}
\label{sec:related}

\begin{figure*}[t]
    \centering
    \includegraphics[width=0.99\textwidth]{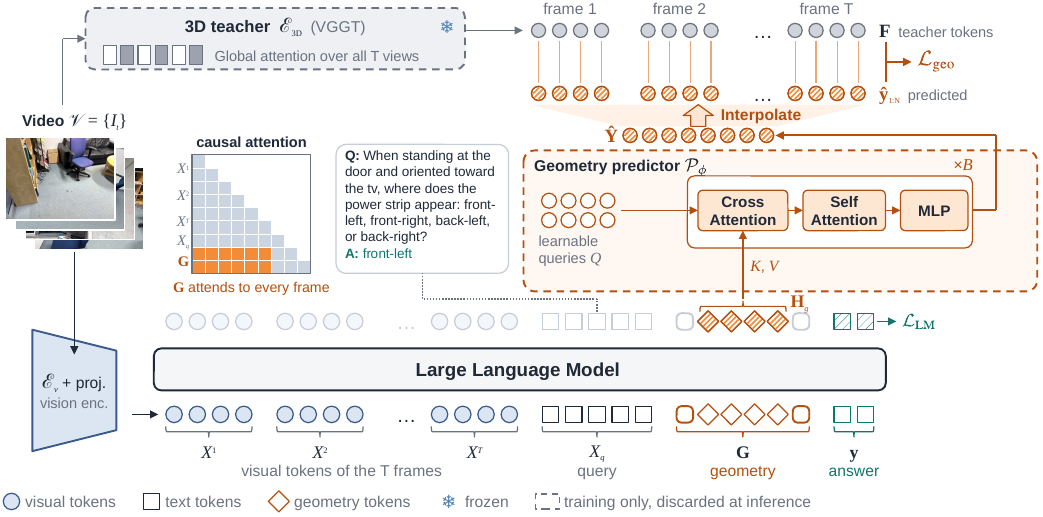}
    \vspace{-0.15cm}
    \caption{\textbf{Overview of \ours.} A short block of geometry tokens is appended after the user query, so that it can attend to every frame. During training, a geometry predictor reconstructs from their hidden states the cross-view features from a frozen 3D geometry teacher. At inference, the 3D teacher and the predictor are discarded, while the model can exploit the geometry internalized by the learned tokens.}
    \label{fig:method}
    \vspace{-0.3cm}
\end{figure*}

\tit{Multimodal Large Language Models}
Building on the success of massive pre-training on large text corpora~\cite{brown2020language,bai2023qwen,grattafiori2024llama}, Multimodal Large Language Models (MLLMs)~\cite{liu2024improved,comanici2025gemini2_5,singh2025gpt5,li2024llavaonevision,bai2025qwen2,bai2025qwen3,wang2025internvl35} extend the reasoning capacity of Large Language Models (LLMs) with visual representations~\cite{tschannen2025siglip,fan2025scaling,simeoni2026dinov3} to act as a unified interface for a multitude of tasks involving modalities other than text, such as images or videos. Although MLLMs can sometimes also generate in the visual domain~\cite{team2024chameleon,wang2024emu3,chen2025janus}, most of these tasks can be linked to the category of Visual-Question Answering (VQA), where the model has to reason and output text in response to a multimodal input. However, recent studies uncover that a coarse visual understanding is often sufficient to record state-of-the-art results on common VQA benchmarks, as the MLLM may rely on textual shortcuts or spurious correlations learned during the large-scale language pre-training~\cite{tong2024eyes,tong2024cambrian,fu2024blink}. Indeed, even frontier MLLMs struggle against visual spatial intelligence questions, which involve the ability to assess object sizes and distances, to recover egocentric and allocentric poses, and to reason about spatial relationships within a scene~\cite{yang2025thinking,wang2026mindcube,jia2026omnispatial,li2026viewspatial}.

\tit{MLLMs for Spatial Intelligence}
To bridge this gap, a first line of research augments MLLMs with explicit 3D geometry priors at inference time by relying on an external 3D foundation encoder~\cite{wang2025vggt,wang2025continuous,lin2026da3}. Early and concurrent efforts inject 3D geometric features into the MLLM visual stream~\cite{wu2025spatial}, align visual representations with instruction-guided 3D reconstructions~\cite{fan2026vlm}, or employ multi-layer geometry injection~\cite{zhang2026spatialstack}.
Rather than treating geometry as a static input, GeoThinker~\cite{li2026thinking} introduces active geometry integration to dynamically fuse 3D cues with 2D visual tokens, while SpaceMind~\cite{zhao2025spacemind} leverages camera poses to guide the fusion. 
To avoid the inference-time latency of external 3D encoders, recent work increasingly explores 3D encoder-free architectures. One group of such approaches shifts the focus onto spatial data scaling~\cite{chen2024spatialvlm,zhang2026flatland,yang2026cambrians,li2026thinking} and curriculum design~\cite{li2026spatialladder}. Another direction tries to learn implicit geometry from 3D teachers, either by learning cross-view correspondences~\cite{yeh2026beyond,nguyen2026multi}, or geometry feature distillation~\cite{huang20253drs}. While these methods leave the architecture unchanged at test time, others learn lightweight spatial modules that are actively consumed by the model during inference~\cite{lin2026beyond,wu2026spatiolm}. A final paradigm internalizes geometry cues into the hidden representations of the MLLM, by predicting geometric properties of the scene from extra annotations~\cite{wang2026learning,yang2026cambrianp}, such as camera poses and depth maps.

\smallbreak
\noindent
Our \ours is also a 3D encoder-free architecture. Compared to previous works, such as GeoVR~\cite{wang2026learning}, we do not distill geometry locally into each visual token, nor do we require explicit annotations for depth maps and camera poses. Instead, we treat geometry features as a global target, and compress them into a compact token set. Having so few tokens for all frames pushes the MLLM to integrate observations across views. Close to our work is 3DThinker~\cite{chen2026think}, which operates a form of geometry compression amid its reasoning chain. Crucially, our geometry tokens are an input to the model, avoiding the generation of long reasoning traces, with dramatic savings in test-time compute. Besides, \ours does not require cold-start training on custom data for subsequent reinforcement learning.

\section{Proposed Method}
\label{sec:method}

We now introduce \ours, a latent geometry compression framework that gives MLLMs a compact representation of scene geometry (Fig.~\ref{fig:method}). Section~\ref{sec:method_preliminaries} first recalls relevant background work and useful notation, while Sections~\ref{sec:method_tokens} and \ref{sec:method_compress} present the details of our method.

\subsection{Preliminaries}
\label{sec:method_preliminaries}

\tinytit{Multimodal Large Language Models}
We consider a standard MLLM architecture composed of a vision encoder $\mathcal{E}_v$, a vision-language projector, and a decoder-only LLM with parameters $\theta$. Given a video $\mathcal{V} = \{I_t\}_{t=1}^{T}$, or a set of $T$ images, the vision encoder and the projector map each frame $I_t$ into $n$ visual tokens $\mathbf{X}^t \in \mathbb{R}^{n \times d}$, where $d$ is the hidden size of the LLM. The visual tokens $\mathbf{X}_v = [\mathbf{X}^1; \dots; \mathbf{X}^T]$ are followed by the tokens of the textual query $\mathbf{X}_q$, and the MLLM is trained to generate the answer $\mathbf{y} = (y_1, \dots, y_L)$ with the next-token prediction objective
\begin{equation}
    \mathcal{L}_{\text{LM}} = - \sum_{l=1}^{L} \log p_\theta \left( y_l \mid \mathbf{X}_v, \mathbf{X}_q, y_{<l} \right).
    \label{eq:lm}
\end{equation}
The vision encoder processes each frame of a clip, independently of the others. Hence, distant frames only interact inside the LLM, under its causal attention mask, and the hidden states of the visual tokens of frame $t$ only depend on the preceding frames $I_1, \dots, I_t$.

\tit{3D Foundation Models}
As the source of latent geometry, we employ VGGT~\cite{wang2025vggt}, a feed-forward transformer that reconstructs a scene from a set of unposed frames or images. VGGT first patchifies each frame independently with DINOv2~\cite{oquab2023dinov2}, and processes the resulting tokens with blocks that alternate frame-wise self-attention, restricted to a single frame, and global self-attention, spanning all frames. From the resulting features, dedicated heads decode camera parameters, depth maps, and point maps in a common reference frame. We take as latent geometry the output of the last global-attention block,
\begin{equation}
    \geotgt = \geoteacher(\mathcal{V}) \in \mathbb{R}^{T \times h \times w \times C},
    \label{eq:teacher}
\end{equation}
where $h \times w$ is the patch grid of each frame and $C$ is the hidden size of VGGT. These features encode geometric properties of the scene, such as camera poses, depth, and cross-view correspondences~\cite{bratulic2026geometric}. For this reason, we aim at internalizing them into the MLLM as strong geometry priors. A simplistic strategy could be to align the hidden states of the MLLM of each visual token to the corresponding features in $\mathbf{F}$. We observe that this distillation objective is suboptimal, in that a visual token in a causal MLLM can only attend up to its position, whereas we ask to reconstruct a target that has interacted with positions of future frames as well.

\subsection{Geometry Tokens}
\label{sec:method_tokens}

To hold the compressed geometry, we extend the vocabulary of the MLLM with three special tokens,
\texttt{<geo\_start>}, \texttt{<geo>}, and \texttt{<geo\_end>}, whose
embeddings are learned during training, and define the block of geometry tokens
\begin{equation}
    \geotoks = \big[ \texttt{<geo\_start>}, \texttt{<geo>}^{\times K}, \texttt{<geo\_end>} \big],
    \label{eq:block}
\end{equation}
where \texttt{<geo>} is repeated $K$ times. The block opens the assistant turn, so that the MLLM processes the sequence $[\mathbf{X}_v; \mathbf{X}_q; \mathbf{G}; \mathbf{y}]$. All \texttt{<geo>} tokens share the same input embedding, so that the block carries no input-specific information before the LLM, and differ only in their positions, encoded by the rotary embedding of the LLM~\cite{su2024roformer}.

This placement has two consequences. First, the geometry tokens have a \textit{global receptive field}: placed after the visual tokens of every frame,
they can aggregate evidence from the whole video, whereas, under causal attention, the visual tokens of frame $t$ only see the first $t$ frames.
Second, they are \textit{never generated}: the block is excluded from the labels
of \cref{eq:lm}, and at inference it is pre-filled with the rest of the
prompt, so that no extra decoding step is needed.

\subsection{Compressing Latent Geometry}
\label{sec:method_compress}

\ours trains the MLLM to compress the latent geometry $\geotgt$ of the input scene into the hidden states of the $K$ geometry tokens. To this end, a predictor network $\gpred$ receives only these hidden states and must reconstruct $\geotgt$ from them. We keep $\gpred$ lightweight on purpose, as a predictor with little capacity can only reconstruct $\geotgt$ if the hidden states of the MLLM already encode it. Since $\gpred$ only reads the geometry tokens, the gradients of the reconstruction loss enter the MLLM through them, and reach the visual tokens through their attention. Unlike feature alignment~\cite{huang20253drs,lin2026beyond}, the target is not tied to individual visual tokens, and the MLLM is free to distribute the scene geometry across the $K$ hidden states.
\\ We begin by flattening $\geotgt$ into a sequence of $N' = T \times h \times
    w$ tokens. As $\geoteacher$ works at a high resolution, $N'$ can reach
several thousand, so we bilinearly interpolate the geometry features
down to a shorter sequence of $N$ tokens, \ie, $\geotgt = [\mathbf{f}_1, \dots,
    \mathbf{f}_N] \in \mathbb{R}^{N \times C}$. As $K \ll N$, the geometry tokens act as an information bottleneck with compression ratio $N / K$, promoting the capture of relevant geometric cues.

\tit{Geometry Predictor}
$\gpred$ is a small transformer~\cite{vaswani2017attention} of $B$ pre-normalized residual blocks. Its only inputs are the hidden states of the $K$ \texttt{<geo>} tokens at the last layer of the LLM, $\mathbf{H}_G \in \mathbb{R}^{K \times d}$, which are first normalized ($\mathrm{LN}$) and linearly projected to the predictor width $d_{\gpred} < d$,
\begin{equation}
    \mathbf{Z} = \mathrm{LN}(\mathbf{H}_G) \, \mathbf{W}_{\text{in}} \in \mathbb{R}^{K \times d_{\gpred}}.
    \label{eq:pred_in}
\end{equation}

Let $\mathrm{Attn}(\cdot,\cdot)$ be the multi-head attention operator, where the first operand acts as the query, and the second operand acts as the key and value embeddings. We feed $\mathbf{Z}$ to $\gpred$ through a cross-attention layer, where $M$ learnable queries $\mathbf{Q} \in \mathbb{R}^{M \times d_{\gpred}}$ read the compressed representation of $\mathbf{Z}$:
\begin{equation}
    \mathbf{Q} \leftarrow \mathbf{Q} + \mathrm{Attn}(\mathrm{LN}(\mathbf{Q}),\mathbf{Z}).
    \label{eq:pred_xa}
\end{equation}
$\mathbf{Q}$ is randomly initialized once at the beginning of training, and it is shared by all samples, so that any information about the input scene must flow through the geometry tokens. We use more queries than geometry tokens, \ie, $M > K$, so that the cross-attention maps the $K$ hidden states to a longer sequence, closer in length to the $N$ target tokens.

Next, the input-conditioned queries are free to aggregate and exchange information through self-attention:
\begin{equation}
    \mathbf{Q} \leftarrow \mathbf{Q} + \mathrm{Attn}(\mathrm{LN}(\mathbf{Q}),\mathrm{LN}(\mathbf{Q})).
    \label{eq:pred_sa}
\end{equation}
Here, we apply rotary position embeddings~\cite{su2024roformer} to queries and keys, so that each query knows which portion of the target it reconstructs.

Then, a two-layer feed-forward network with weights $\mathbf{W}_1 \in \mathbb{R}^{d_{\gpred} \times 4 d_{\gpred}}$, $\mathbf{W}_2 \in \mathbb{R}^{4 d_{\gpred} \times d_{\gpred}}$ and GELU activation $\sigma$ processes each query independently:
\begin{equation}
    \mathbf{Q} \leftarrow \mathbf{Q} + \sigma \big( \mathrm{LN}(\mathbf{Q}) \, \mathbf{W}_1 \big) \, \mathbf{W}_2.
    \label{eq:pred_mlp}
\end{equation}

\cref{eq:pred_xa,eq:pred_sa,eq:pred_mlp} form a single block of $\gpred$, which is repeated $B$ times with separate parameters. After $B$ blocks, the queries are further normalized and linearly projected to the hidden size of $\geoteacher$:
\begin{equation}
    \widetilde{\mathbf{Y}} = \gpred(\mathbf{H}_G) = \mathrm{LN}(\mathbf{Q}) \, \mathbf{W}_{\text{out}} \in \mathbb{R}^{M \times C}.
    \label{eq:pred_out}
\end{equation}

As the number of queries $M$ is fixed, while the number of target tokens $N$ varies with the number and resolution of the input frames, we linearly interpolate $\widetilde{\mathbf{Y}}$ along the flattened token axis to the target length $N$, and denote the resulting reconstruction of $\geotgt$ as $\hat{\mathbf{Y}} = [\hat{\mathbf{y}}_1,\dots,\hat{\mathbf{y}}_N]$.

\tit{Training Objective}
As a few channels of $\geotgt$ are much larger than the others, we first standardize each channel over the $N$ tokens of the sample, so that the loss is not dominated by them. We then measure the reconstruction error with a cosine distance and a squared-error term,
\begin{equation}
    \mathcal{L}_{\text{geo}} = \frac{1}{N} \sum_{n=1}^{N} \left[ 1 - \cos \left( \hat{\mathbf{y}}_n, \mathbf{f}_n \right) + \frac{1}{C} \left\lVert \hat{\mathbf{y}}_n - \mathbf{f}_n \right\rVert_2^2 \right],
    \label{eq:geo}
\end{equation}
where the cosine aligns directions and the squared error preserves magnitudes. The final objective is a weighted sum of next-token prediction and geometry reconstruction losses:
\begin{equation}
    \mathcal{L} = \mathcal{L}_{\text{LM}} + \lambda \, \mathcal{L}_{\text{geo}},
    \label{eq:total}
\end{equation}
where $\lambda$ is a hyperparameter that balances the two terms.

\tit{Inference}
After training, both the 3D foundation model $\geoteacher$ and the predictor
$\gpred$ are discarded. The only overhead with respect to the original MLLM is
the addition of $K + 2$ tokens in the prompt. These tokens are part of the input, and are processed in parallel with the rest of the prompt during the pre-filling pass. For a 32-frame input video, the geometry tokens account for roughly $3\%$ of the input sequence.

\section{Experiments}
\label{sec:experiments}

\tinytit{Implementation Details}
By default, we apply \ours on the popular MLLM Qwen3-VL~\cite{bai2025qwen3}, at the 2B and 8B parameter scales. The number of extra geometry tokens $K$ is set to just 128. For the geometry predictor $\gpred$, we use $B=4$ blocks, $M=1024$ learnable queries, and a hidden size $d_{\gpred} = 512$. VGGT features are pre-extracted for efficient training, and we apply bilinear interpolation so as to store at most $N=4096$ tokens per video. The weight of the geometry reconstruction loss $\lambda$ is set to 1.  We train our models on a mixed dataset of VSI-590K~\cite{yang2026cambrians} and the VSI split of VLM-3R~\cite{fan2026vlm}, predominantly containing video spatial questions. To keep experiments tractable, we set the resolution of each frame so that the LLM backbone processes at most $128$ tokens per frame, and we sample 32 frames per video. Additional details are provided in Appendix A.

\subsection{Results on VSI-Bench}
\label{sec:exp_vsi}

\tinytit{Experimental Setup}
VSI-Bench~\cite{yang2025thinking} tests visual-spatial reasoning with more than 5{,}000 questions about videos of real indoor scenes, spanning object counting, metric measurements, relative direction and distance, route planning, and appearance order. The benchmark remains challenging even for proprietary models, \eg GPT-5~\cite{singh2025gpt5} scores only 55.0. Multiple-choice questions are scored by exact-match accuracy, and numerical-answer questions by Mean Relative Accuracy (MRA), \ie the fraction of predictions whose relative error is below a predefined set of thresholds. For each model, we also report TFLOPs and latency averaged per question, measured on a single NVIDIA A100 GPU\footnote{We cannot profile SpaceMind~\cite{zhao2025spacemind}, as its code is not publicly released.}.

\tit{Small Scale}
According to Table~\ref{tab:vsi}, \ours-2B scores 71.6, outperforming GeoVR-2B and GeoVR-4B~\cite{wang2026learning} by 2.5 and 2.0 points. This is of particular importance, as GeoVR trains on the same data as \ours, and it is also a 3D encoder-free model based on the same Qwen3-VL-2B backbone, although it distills local geometry in the form of VGGT features, depth maps, and camera poses. Notably, the largest gains over GeoVR-2B are on relative direction ($+4.5$) and route planning ($+3.6$), two tasks that require relating observations across the whole video. Besides, we highlight that \ours-2B stands as the fastest method, with the extra 128 geometry tokens adding only 0.6 TFLOPs and 1\,ms over the vanilla Qwen3-VL-2B. \ours-2B is also competitive with larger models. It matches SpatioLM-8B~\cite{wu2026spatiolm} (71.6) with $6.5\times$ fewer TFLOPs, and surpasses SpatialStack-5B~\cite{zhang2026spatialstack} and SpaceMind-8B~\cite{zhao2025spacemind}, which both run VGGT~\cite{wang2025vggt} along with the MLLM for each query.

\tit{Medium Scale}
\ours-8B ranks second on VSI-Bench with 73.2, only 0.5 points below Cambrian-P-7B~\cite{yang2026cambrianp}, at roughly one third of its cost (84.5 \vs 255.1 TFLOPs, 598 \vs 1,833\,ms per query). Remarkably, \ours-8B also outperforms GeoThinker-8B~\cite{li2026thinking}, which shares the same Qwen3-VL-8B backbone, but is trained on a much larger dataset and runs VGGT at inference time, making it $2.8\times$ more expensive in TFLOPs and $3.2\times$ slower than \ours-8B. More broadly, \ours-8B outperforms every medium-scale model that runs a 3D encoder at inference, including SpatialStack-5B ($+5.7$, with $4\times$ fewer TFLOPs) and SpaceMind-8B ($+3.6$), and beats SpatioLM-8B by 1.6 points at half its TFLOPs. Compared to the vanilla Qwen3-VL-8B, the geometry tokens increase both TFLOPs and latency by only $3\%$, as they add just 128 tokens to the input.
\\

\noindent We note that 3DThinker-7B~\cite{chen2026think}, a 3D encoder-free model trained with reinforcement learning to generate reasoning traces, records the highest latency in Table~\ref{tab:vsi}. Notably, it is much slower than SpatialStack-5B or GeoThinker-8B, although they require a VGGT forward pass for each query. This motivates research like \ours, which delivers strong results without extra encoders or long chains of thought.

\begin{table*}[!t]
\caption{Performance comparison on VSI-Bench. ``w/o $\mathcal{E}_{3D}$'' indicates a model does not require a 3D foundation model during inference. \textbf{Bold} highlights the best score; \underline{underline} is the second-best. For TFLOPs and Latency, the lower the value, the faster the model.}
\label{tab:vsi}
\vspace{-0.2cm}
    \centering
    \resizebox{\linewidth}{!}{
    \begin{tabular}{ l | c | c | c | c | c c c c | c c c c }
        \toprule

        \multirow{2}{*}{\textbf{Model}}
        & \multicolumn{1}{c|}{\textbf{w/o}} 
        & \multirow{2}{*}{\textbf{TFLOPs}} 
        & \multirow{2}{*}{\shortstack{\textbf{Latency}\\\textbf{(ms)}}}
        & \multirow{2}{*}{\textbf{Avg.}} 
        & \multicolumn{4}{c|}{\cellcolor{orange!10}\textbf{Numerical Answer}} 
        & \multicolumn{4}{c}{\cellcolor{yellow!10}\textbf{Multiple-Choice Answer}} 
        \\

         \cmidrule(lr){6-9} \cmidrule(lr){10-13} 
        
         &\textbf{$\mathcal{E}_{3D}$}
         &
         &
         &
         &\rotatebox{0}{\textit{Obj. Count}} 
         &\rotatebox{0}{\textit{Abs. Dist}} 
         &\rotatebox{0}{\textit{Obj. Size}} 
         &\rotatebox{0}{\textit{Room Size}} 
         &\rotatebox{0}{\textit{Rel. Dis}}  
         &\rotatebox{0}{\textit{Rel. Dir}} 
         &\rotatebox{0}{\textit{Route Plan}} 
         &\rotatebox{0}{\textit{Appr. Order}}
         \\

        \midrule
         
         GPT-5~\cite{singh2025gpt5}
         & - & - & - & 55.0 & 53.3 & 34.4 & 73.3 & 47.5 & 63.7 & 48.6 & 50.2 & 68.9 \\

         \midrule

        \rowcolor{MidRow} 
        \multicolumn{13}{l}{\textit{Open-sourced General Models}}\\
        
         InternVL3.5-2B~\cite{wang2025internvl35}
         & \cmark & 26.3 & 277.9 & 50.0 & 69.8 & 38.9 & 62.2 & 38.1 & 51.4 & 47.5 & 39.7 & 52.8 \\
         
         Qwen2.5-VL-3B~\cite{bai2025qwen2}
         & \cmark & 41.6 & 409.5 & 28.7 & 41.8 & 13.7 & 18.6 & 26.8 & 35.4 & 43.1 & 30.4 & 20.1 \\
         
         Qwen3-VL-2B~\cite{bai2025qwen3}
         & \cmark & 26.1 & 281.2 & 53.2 & 65.8 & 40.5 & 72.4 & 51.2 & 50.1 & 45.1 & 34.0 & 66.2 \\
         
         Qwen3-VL-8B~\cite{bai2025qwen3}
         & \cmark & 82.0 & 581.7 & 59.4 & 68.7 & 50.4 & 76.3 & 59.6 & 60.0 & 51.1 & 38.7 & 70.7 \\

         \midrule

        \rowcolor{MidRow} 
        \multicolumn{13}{l}{\textit{Spatial Intelligence Models - Small Scale}}\\

        Spatial-MLLM-4B~\cite{wu2025spatial}
        & \xmark & 156.7 & 1455.6 & 48.4 & 65.3 & 34.8 & 63.1 & 45.1 & 41.3 & 46.2 & 33.5 & 46.3 \\
        
        Cambrian-S-3B~\cite{yang2026cambrians}
        & \cmark & 104.5 & 1104.1 & 57.3 & \textbf{70.7} & 40.6 & 68.0 & 46.3 & 64.8 & 61.9 & 27.3 & 78.8 \\
        
        SpatialLadder-3B~\cite{li2026spatialladder}
        & \cmark & 108.4 & 1345.3 & 45.7 & 63.5 & 34.3 & 61.7 & 43.9 & 45.4 & 44.8 & 35.6 & 36.4 \\

        VST-3B-SFT~\cite{yang2026visual}
        & \cmark & \underline{90.7} & \underline{958.3} & 57.9 & 69.3 & 45.4 & 71.8 & 62.4 & 59.0 & 46.0 & 38.7 & 70.2 \\

        GeoVR-2B~\cite{wang2026learning}
        & \cmark & 206.0 & 1976.5 & 69.1 & 67.7 & 54.5 & 73.9 & \underline{72.3} & \underline{71.3} & 80.7 & \underline{45.9} & \underline{86.7} \\

        GeoVR-4B~\cite{wang2026learning}
        & \cmark & 436.8 & 4015.0 & \underline{69.6} & 65.6 & \textbf{58.1} & \underline{75.5} & 71.6 & 70.0 & \textbf{89.3} & 41.2 & 85.6 \\

        \rowcolor{OurColor}
        \textbf{\ours-2B (Ours)}
        & \cmark & \textbf{26.7} & \textbf{282.1} & \textbf{71.6} & \underline{70.3} & \underline{56.1} & \textbf{77.8} & \textbf{73.4} & \textbf{72.3} & \underline{85.2} & \textbf{49.5} & \textbf{88.2} \\

        \midrule
        \rowcolor{MidRow} 
        \multicolumn{13}{l}{\textit{Spatial Intelligence Models - Medium Scale}}\\

        SpatialStack-5B~\cite{zhang2026spatialstack}
        & \xmark & 339.9 & 2304.6 & 67.5 & 71.0 & 55.6 & 69.1 & 68.2 & 67.3 & 84.1 & 41.2 & 83.5 \\
        
        VLM-3R-7B~\cite{fan2026vlm}
        & \xmark & 185.8 & 1114.5 & 60.9 & 70.2 & 49.4 & 69.2 & 67.1 & 65.4 & 80.5 & 45.4 & 40.1 \\
        
        SpaceMind-8B~\cite{zhao2025spacemind}
        & \xmark & - & - & 69.6 & 73.3 & \textbf{61.4} & \underline{77.3} & 74.2 & 67.2 & 88.4 & 44.3 & 70.6 \\
        
        ViPS-8B~\cite{lin2026beyond}
        & \xmark & 287.6 & 1934.6 & 63.8 & \textbf{82.6} & 50.5 & \textbf{81.4} & 64.1 & 62.8 & 64.1 & 46.2 & 58.3 \\

        GeoThinker-8B~\cite{li2026thinking}
        & \xmark & 232.7 & 1933.7 & 72.6 & - & - & - & - & - & - & - & - \\
        
        3DThinker-7B~\cite{chen2026think}
        & \cmark & 339.8 & 4532.9 & 63.7 & - & - & - & - & - & - & - & - \\
        
        Cambrian-S-7B~\cite{yang2026cambrians}
        & \cmark & 151.6 & 1372.5 & 67.5 & 73.2 & 50.5 & 74.9 & 72.2 & 71.1 & 76.2 & 41.8 & 80.1 \\

        VST-7B-SFT~\cite{yang2026visual}
        & \cmark & \underline{149.6} & \underline{1058.4} & 60.6 & 72.0 & 44.4 & 74.3 & 68.3 & 59.7 & 55.8 & 44.9 & 65.2 \\

        SpatioLM-8B~\cite{wu2026spatiolm}
        & \cmark & 172.7 & 1221.8 & 71.6 & \underline{81.9} & 55.7 & 75.2 & 71.5 & \textbf{78.2} & 74.4 & \underline{47.9} & \underline{87.8} \\
        
        Cambrian-P-7B~\cite{yang2026cambrianp}
        & \cmark & 255.1 & 1833.0 & \textbf{73.7} & 74.9 & \underline{60.1} & 76.0 & \textbf{76.9} & \underline{74.8} & \textbf{89.5} & \textbf{52.6} & 85.0 \\

        \rowcolor{OurColor}
        \textbf{\ours-8B (Ours)}
        & \cmark & \textbf{84.5} & \textbf{597.8} & \underline{73.2} & 74.5 & 58.1 & 76.8 & \underline{76.7} & 74.2 & \underline{89.1} & \underline{47.9} & \textbf{88.5} \\
        
        \bottomrule
    \end{tabular}
}
\vspace{-0.253cm}
\end{table*}

\begin{table*}[t]
\caption{Results on several out-of-domain benchmarks for spatial VQA, requiring reasoning across single- and multi-image inputs. We additionally report an efficiency analysis in terms of average TFLOPs per single-image (SI) and multi-image (MI) question. \textbf{Bold} highlights the best score; \underline{underline} is the second-best.}
\label{tab:ood}
\vspace{-0.2cm}
\centering
\resizebox{\linewidth}{!}{
    \begin{tabular}{l | c c | c | c c c c c c c c}
         \toprule
         \multirow{2}{*}{\textbf{Model}}
         & \multicolumn{2}{c|}{\textbf{TFLOPs}}
         & \multirow{2}{*}{\textbf{Avg.}}
         & \multirow{2}{*}{\textbf{SPBench}} & \multirow{2}{*}{\textbf{ViewSpatial}} & \multirow{2}{*}{\textbf{BLINK}} & \multirow{2}{*}{\textbf{CV-Bench}} & \multirow{2}{*}{\textbf{SPAR-Bench}} & \multirow{2}{*}{\textbf{OmniSpatial}} & \multirow{2}{*}{\textbf{MindCube}} & \multirow{2}{*}{\textbf{MMSI-Bench}} \\
         \cmidrule(lr){2-3}
         & \textbf{SI} & \textbf{MI} & & & & & & & & & \\

         \midrule
         \rowcolor{MidRow}
         \multicolumn{12}{l}{\textit{Small Scale}} \\

         Cambrian-S-3B~\cite{yang2026cambrians}
         & 37.4 & 24.7 & \underline{43.9} & 57.1 & 38.5 & \underline{43.0} & \underline{73.0} & 31.5 & \textbf{42.5} & \underline{38.4} & \textbf{27.5} \\

         GeoVR-2B~\cite{wang2026learning}
         & \underline{2.0} & \underline{8.7} & 42.6 & 65.8 & \textbf{41.5} & 40.3 & 65.9 & \underline{34.0} & 37.1 & 32.1 & 24.3 \\

         GeoVR-4B~\cite{wang2026learning}
         & 3.7 & 16.1 & 42.1 & \textbf{68.6} & 36.9 & 39.5 & 63.6 & 32.6 & 36.1 & 33.7 & 25.8 \\

         \rowcolor{OurColor}
         \textbf{\ours-2B (Ours)}
         & \textbf{1.3} & \textbf{3.9} & \textbf{45.9} & \underline{67.1} & \underline{40.6} & \textbf{44.8} & \textbf{73.3} & \textbf{34.1} & \underline{40.3} & \textbf{40.9} & \underline{26.3} \\

         \midrule
         \rowcolor{MidRow}
         \multicolumn{12}{l}{\textit{Medium Scale}} \\

         Cambrian-S-7B~\cite{yang2026cambrians}
         & \underline{74.2} & \underline{49.3} & 43.9 & 55.5 & \textbf{40.6} & 43.4 & 74.6 & \textbf{37.3} & 38.0 & 37.4 & 24.4 \\

         Cambrian-P-7B~\cite{yang2026cambrianp}
         & 87.3 & 62.6 & \underline{46.3} & \underline{61.7} & \textbf{40.6} & \underline{44.2} & \textbf{76.5} & \underline{35.9} & \underline{44.8} & \underline{38.4} & \textbf{28.0} \\

         \rowcolor{OurColor}
         \textbf{\ours-8B (Ours)}
         & \textbf{5.2} & \textbf{13.3} & \textbf{47.7} & \textbf{68.7} & \underline{38.7} & \textbf{48.3} & \underline{75.4} & 35.2 & \textbf{45.3} & \textbf{42.3} & \underline{27.8} \\
         \bottomrule
    \end{tabular}
}
\vspace{-0.4cm}
\end{table*}

\subsection{Results on Out-of-Domain Benchmarks}
Although \ours is specifically trained for video spatial understanding, we test its robustness on eight spatial VQA benchmarks that entail reasoning over single- and multi-image inputs, namely SPBench~\cite{li2026spatialladder}, ViewSpatial~\cite{li2026viewspatial}, BLINK~\cite{fu2024blink}, CV-Bench~\cite{tong2024cambrian}, SPAR-Bench~\cite{zhang2026flatland}, OmniSpatial~\cite{jia2026omnispatial}, MindCube~\cite{wang2026mindcube}, and MMSI-Bench~\cite{yang2026mmsi}. We compare against GeoVR~\cite{wang2026learning}, Cambrian-S~\cite{yang2026cambrians}, and Cambrian-P~\cite{yang2026cambrianp}, as they are trained on comparable video data and, like \ours, inject geometry at training time without a 3D encoder at inference. Results are reported in Table~\ref{tab:ood}, together with the average TFLOPs per single- (SI) and multi-image (MI) question. Note that the Cambrian models consume more TFLOPs on single-image questions because they apply tiling only when the input is a single image.

\tit{Small Scale} \ours-2B obtains an average of 45.9, $+2.0$ points above Cambrian-S-3B, and $+3.3$ and $+3.8$ points above GeoVR-2B and GeoVR-4B. It outperforms both GeoVR models on six of the eight benchmarks, trailing GeoVR-2B only on ViewSpatial and GeoVR-4B only on SPBench. The largest gains are on MindCube ($+8.8$ over GeoVR-2B), which asks to reason about multiple viewpoints, followed by CV-Bench ($+7.4$) and BLINK ($+4.5$). Against Cambrian-S-3B, \ours-2B also wins six benchmarks, with the largest margin on SPBench ($+10.0$), and trails only on OmniSpatial and MMSI-Bench. On the efficiency side, \ours-2B is the cheapest model in the table.

\tit{Medium Scale} \ours-8B reaches the highest average in the table (47.7), 1.4 points above Cambrian-P-7B and 3.8 above Cambrian-S-7B. \ours-8B and Cambrian-P-7B split the eight benchmarks evenly: \ours-8B wins on SPBench ($+7.0$), BLINK ($+4.1$), MindCube ($+3.9$), and OmniSpatial ($+0.5$), while Cambrian-P-7B leads on ViewSpatial, CV-Bench, SPAR-Bench, and MMSI-Bench. However, \ours-8B runs at a fraction of the compute: for instance, it requires $17\times$ fewer TFLOPs than Cambrian-P-7B on single-image questions (5.2 \vs 87.3) and $4.7\times$ fewer on multi-image ones (13.3 \vs 62.6). Moreover, even \ours-2B is competitive with the much larger Cambrian models: it trails Cambrian-P-7B by only 0.4 points on average, with a better accuracy on SPBench, BLINK, and MindCube, and even outperforms Cambrian-S-7B by 2.0 points on average.

\begin{table*}[!t]
\caption{Ablation studies and other experiments on VSI-Bench. We also report the average accuracy on VSI-Debiased, which is a balanced subset of VSI-Bench. \colorbox{OurColor}{Orange} rows correspond to the proposed \ours. $\dagger$ indicates that a model is trained on the same data as \ours. Within each group, \textbf{bold} highlights the best score and \underline{underline} the second-best.}
\label{tab:ablation}
\vspace{-0.2cm}
\centering
\resizebox{\linewidth}{!}{%
        \begin{tabular}{ l | c | c | c c c c | c c c c | c }
        \toprule

        & \multicolumn{10}{c|}{\textbf{VSI-Bench}}
        & \multirow{3}{*}{\begin{tabular}{@{}c@{}}\textbf{VSI}\\\textbf{Debiased}\end{tabular}}
        \\

        \cmidrule(lr){2-11} 

        & \multirow{2}{*}{\textbf{TFLOPs}} 
        & \multirow{2}{*}{\textbf{Avg.}} 
        & \multicolumn{4}{c|}{\cellcolor{orange!10}\textbf{Numerical Answer}} 
        & \multicolumn{4}{c|}{\cellcolor{yellow!10}\textbf{Multiple-Choice Answer}} 
        & 
        \\

        \cmidrule(lr){4-7} \cmidrule(lr){8-11} 

        &
        &
        &\textit{Obj. Count}
        &\textit{Abs. Dist}
        &\textit{Obj. Size}
        &\textit{Room Size}
        &\textit{Rel. Dis}
        &\textit{Rel. Dir}
        &\textit{Route Plan}
        &\textit{Appr. Order}
        &
        \\

        \midrule

        Qwen3-VL-2B$^{\dagger}$~\cite{bai2025qwen3}
        & 26.1 & 69.5 & 71.4 & 54.6 & 77.1 & 73.0 & 70.3 & 80.2 & 43.8 & 85.4 & 64.3 \\
        \rowcolor{LightGray}
        $+$ VGGT~\cite{wang2025vggt}
        & 106.2 & 72.2 & 72.0 & 62.4 & 77.4 & 74.0 & 71.3 & 89.1 & 46.4 & 84.6 & 66.7 \\

        \midrule
        \rowcolor{MidRow}
        \multicolumn{12}{l}{\textit{Different Geometry Injection Strategies}} \\

        Camera Tokens \small (Local)
        & 26.2 & 70.2 & 72.2 & 55.9 & 77.0 & 73.6 & 71.1 & 79.5 & 48.5 & 83.8 & 63.5 \\
        
        Visual Tokens \small (Local)
        & 26.1 & 70.5 & \underline{72.4} & \underline{56.1} & \underline{77.6} & 72.8 & 71.3 & 80.5 & 48.5 & 85.3 & 64.5 \\
        
        Last-Frame Visual Tokens \small (Global)
        & 26.1 & 70.9 & \textbf{72.8} & 56.0 & \underline{77.6} & \textbf{75.2} & \textbf{73.4} & 78.8 & 46.4 & \underline{87.4} & \underline{65.3} \\
        
        \rowcolor{OurColor}
        \textbf{Geometry Tokens} \small (Global)
        & 26.7 & \textbf{71.6} & 70.3 & \underline{56.1} & \textbf{77.8} & 73.4 & \underline{72.3} & \textbf{85.2} & \underline{49.5} & \textbf{88.2} & \textbf{66.1} \\

        Geometry + Visual Tokens \small (Loc. + Glob.)
        & 26.7 & \underline{71.2} & 72.2 & \textbf{57.0} & 76.6 & \underline{74.3} & 71.0 & 81.5 & \textbf{52.1} & 85.1 & 64.8 \\

        Geometry Tokens, $\lambda=0$
        & 26.7 & 69.6 & 70.2 & 53.7 & 77.5 & 72.5 & 70.3 & \underline{82.2} & 44.4 & 85.9 & 64.6 \\

        \midrule
        \rowcolor{MidRow}
        \multicolumn{12}{l}{\textit{Different Vision Teachers}} \\

        DINOv3-L~\cite{simeoni2026dinov3} \small (Single-Frame Encoder)
        & 26.7 & 70.1 & \textbf{70.5} & 54.9 & 77.5 & 72.4 & 69.4 & \underline{83.7} & \underline{46.9} & 85.3 & 63.9 \\
        Mage-ViT~\cite{yang2026mage} \small (Video Encoder)
        & 26.7 & \underline{70.3} & 69.8 & \textbf{56.3} & \underline{77.6} & \textbf{73.8} & \underline{69.9} & 82.0 & \underline{46.9} & \underline{86.4} & \underline{64.4} \\
        \rowcolor{OurColor}
        \textbf{VGGT}~\cite{wang2025vggt} \small (Geometry Encoder)
        & 26.7 & \textbf{71.6} & \underline{70.3} & \underline{56.1} & \textbf{77.8} & \underline{73.4} & \textbf{72.3} & \textbf{85.2} & \textbf{49.5} & \textbf{88.2} & \textbf{66.1} \\

        \midrule
        \rowcolor{MidRow}
        \multicolumn{12}{l}{\textit{Different MLLM Backbones}} \\

        Qwen2.5-VL-3B$^{\dagger}$~\cite{bai2025qwen2}
        & 41.6 & 64.1 & \textbf{70.8} & 46.5 & 72.2 & 61.7 & 61.4 & 74.4 & 44.8 & 81.2 & 58.4 \\
        \rowcolor{OurColor}
        $+$ \textbf{\ours (Ours)}
        & 42.4 & \textbf{66.1} & 69.9 & \textbf{47.9} & \textbf{73.2} & \textbf{70.6} & \textbf{62.7} & \textbf{76.0} & \textbf{45.4} & \textbf{83.2} & \textbf{60.1} \\

        \midrule
        InternVL3.5-2B$^{\dagger}$~\cite{wang2025internvl35}
        & 26.3 & 65.8 & 71.6 & 49.5 & 72.9 & 65.8 & \textbf{65.5} & 73.3 & 48.3 & 79.1 & 59.6 \\
        \rowcolor{OurColor}
        $+$ \textbf{\ours (Ours)}
        & 26.9 & \textbf{67.5} & \textbf{72.8} & \textbf{50.2} & \textbf{73.0} & \textbf{70.0} & 64.6 & \textbf{75.6} & \textbf{50.0} & \textbf{83.7} & \textbf{60.8} \\

        \midrule
        Qwen3-VL-8B$^{\dagger}$~\cite{bai2025qwen3}
        & 82.0 & 71.2 & 72.6 & 56.3 & 74.9 & 75.1 & 72.1 & 84.4 & 46.9 & 87.5 & 65.6 \\
        \rowcolor{OurColor}
        $+$ \textbf{\ours-8B (Ours)}
        & 84.5 & \textbf{73.2} & \textbf{74.5} & \textbf{58.1} & \textbf{76.8} & \textbf{76.7} & \textbf{74.2} & \textbf{89.1} & \textbf{47.9} & \textbf{88.5} & \textbf{67.9} \\
        
        \bottomrule
    \end{tabular}
}
\vspace{0.1cm}

\includegraphics[width=\linewidth]{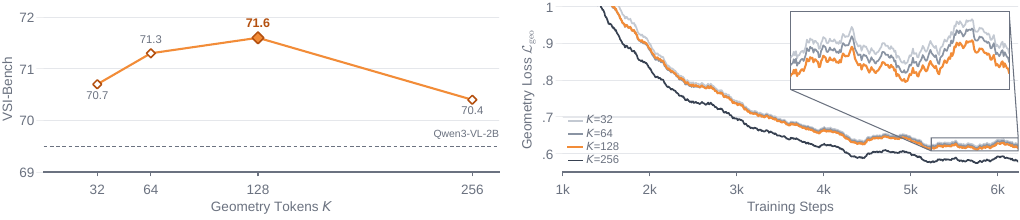}
\vspace{-0.7cm}
\captionof{figure}{VSI-Bench performance (left) and geometry loss training curve (right) while varying the number of geometry tokens $K$.}
\label{fig:ablation_k}
\vspace{-0.3cm}
\end{table*}

\subsection{Ablation Studies}
\label{sec:ablation}

In Table~\ref{tab:ablation}, we examine the main design choices in \ours, using Qwen3-VL-2B as the reference backbone. We report performance and TFLOPs per spatial question on VSI-Bench, as well as the average score on VSI-Debiased~\cite{brown2026benchmark}.

\tit{A 3D Encoder at Inference} We first measure how much the model gains from direct access to 3D features. To this end, we train Qwen3-VL-2B twice on the same spatial QA data, with and without VGGT features added to its projected visual tokens. VGGT raises the VSI-Bench score from 69.5 to 72.2, but it also increases the average cost per query by $4\times$, from 26.1 to 106.2 TFLOPs, as it runs on every frame.

\tit{Geometry Injection Strategies} In addition to our global supervision target, we explore the following alternatives: (1) \textit{Camera tokens} - inspired by previous work~\cite{wang2026learning,yang2026cambrianp}, we append after each frame a new token supervised by the camera pose as extracted by VGGT. This brings modest gains, mostly on route planning ($+4.7$). (2) \textit{Dense local supervision on visual tokens} - we align the hidden states of \textit{all} the visual tokens with the corresponding VGGT features. For this, we independently feed each token of each frame out of the MLLM backbone through an MLP predictor~\cite{huang20253drs,wang2026learning}, whose output is scored against the same objective as \ours (cf. \cref{eq:geo}).
\begin{figure*}[t]
\centering
\includegraphics[width=0.49\linewidth]{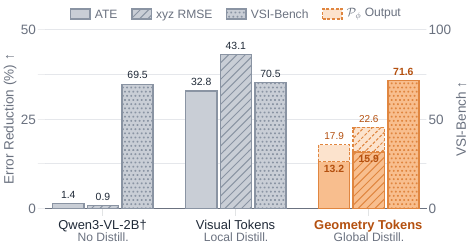}
\hfill
\includegraphics[width=0.49\linewidth]{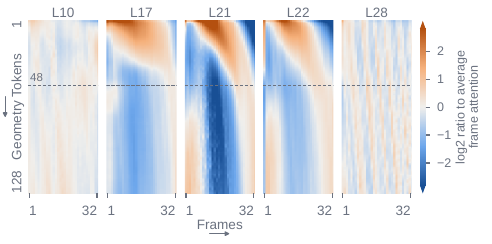}
\vspace{-0.2cm}
\caption{Geometry token analysis. Left: probing local geometry from the visual hidden states, as error reduction from the original Qwen3-VL-2B on camera poses (ATE) and world coordinates (xyz RMSE) extracted by VGGT. Right: attention from the $128$ geometry tokens of \ours-2B to the $32$ input frames at five LLM layers, as $\log_2$ ratio to the average attention of all the geometry tokens to the same frame.}
\label{fig:probe}
\vspace{-0.3cm}
\end{figure*}
This strategy achieves $+1.0$ points over the baseline, although it has little impact on VSI-Debiased ($+0.2$). (3) \textit{Global supervision on the last frame tokens} - we reconstruct the dense VGGT feature map by feeding the predictor $\gpred$ with the visual tokens of the last frame only, which can attend to each preceding frame. Notably, supervising this token subset has marginal gains over supervising the tokens of all frames (70.9 \vs 70.5), suggesting that global compression can be as effective as dense local distillation. (4) \textit{Global supervision on the geometry tokens} - we replace the input to the predictor $\gpred$ with dedicated geometry tokens, resulting in the proposed \ours model. Note that we use 128 tokens, which, at our resolution, closely matches the number of tokens per frame, and thus is a fair comparison to (3). Among the encoder-free alternatives, the geometry tokens achieve the best score on both VSI-Bench and VSI-Debiased. We highlight that relative direction questions benefit the most from direct VGGT features ($+8.9$ over baseline), and the geometry tokens stand as the runner-up alternative with a large margin. (5) \textit{Global and local supervision} - we combine the reconstruction of VGGT features from both the geometry tokens, as a global target, and, concurrently, from the visual tokens, as dense local targets. Adding global supervision improves over local distillation, while the combination loses 1.3 points on VSI-Debiased from the global supervision alone. (6) \textit{Geometry tokens without supervision} - to check that the gains of \ours really come from geometry supervision and are not an artifact of having extra tokens in the input sequence, we train a variant where the geometry tokens are present, but not supervised by any objective. In practice, this is achieved by setting the weight of the reconstruction loss $\lambda$ to 0. The results are similar to the baseline, confirming that the training objective, and not the position of the geometry tokens, explains the benefits of \ours.

\tit{Different Vision Teachers} We discuss two representative models as alternatives to the supervision of VGGT. (1)~\textit{DINOv3-L~\cite{simeoni2026dinov3}} - a strong vision encoder which, unlike VGGT, processes each frame separately and is not trained with geometry supervision. DINOv3-L barely improves over the baseline, and even hurts on VSI-Debiased. (2) \textit{Mage-ViT~\cite{yang2026mage}} - a state-of-the-art video encoder, that, like VGGT, processes all the frames together, although its features are not explicitly trained for scene reconstruction. As with DINOv3-L, Mage-ViT delivers marginal gains on VSI-Bench ($+0.8$), and almost no gain on VSI-Debiased ($+0.1$). Conversely, setting VGGT as the teacher leads to consistent gains, suggesting that cross-frame interaction and geometry supervision are the levers for superior spatial understanding.

\tit{Different MLLM Backbones} We extend \ours to Qwen2.5-VL-3B~\cite{bai2025qwen2}, InternVL3.5-2B~\cite{wang2025internvl35}, and the larger Qwen3-VL-8B~\cite{bai2025qwen3}, using the instruction-tuned version of each family. \ours improves the spatial reasoning of all of them, with a negligible increase in their inference cost.

\tit{Number of Geometry Tokens} Increasing the number of geometry tokens $K$ lowers the geometry reconstruction loss (Figure~\ref{fig:ablation_k}, right), and this correlates with spatial understanding performance up to 128 tokens (Figure~\ref{fig:ablation_k}, left). However, further scaling to 256 tokens registers a regression. Similar non-monotonic trends appear in latent-token MLLMs and predictive representation learning~\cite{assran2023self,xie2022simmim,yu2024image,chen2026think}: an overly wide token bottleneck eases auxiliary target recovery inside $\gpred$ without forcing the backbone to 
compress 3D structure.

\smallbreak

\noindent Appendix B presents additional ablation studies on the size of the geometry predictor $\gpred$, the position of the geometry tokens, and the role of normalization on VGGT features.

\subsection{Geometry Token Analysis}
\label{sec:exp_probe}

\tit{Probing Local Geometry}
We freeze each model and fit MLP probes on the last-layer hidden states of its visual tokens, to regress the camera pose of each frame and the world coordinates of the scene points covered by each token, both extracted by VGGT~\cite{wang2025vggt}. Each probe is trained on 1,000 videos from our train set and tested on videos from VSI-Bench. The experimental setup is detailed in Appendix B.

\noindent As shown in Fig.~\ref{fig:probe} (left), fine-tuning on spatial VQA data barely changes the probe errors, as Qwen3-VL-2B$^{\dagger}$ reduces ATE and xyz RMSE by only $1.4\%$ and $0.9\%$. Conversely, \ours reduces them by $13.2\%$ and $15.9\%$, and by $17.9\%$ and $22.6\%$ when probing the tokens at the output of $\gpred$. Hence, the training objective, rather than the data, makes the visual tokens encode local geometry, even if only the geometry tokens are supervised. Local distillation, which supervises every visual token, reduces them by $32.8\%$ and $43.1\%$, but scores $70.5$ on VSI-Bench, below \ours-2B. Therefore, encoding more local geometry in the visual tokens is not sufficient by itself for stronger spatial reasoning.

\tit{Frame Attention of the Geometry Tokens}
Across the questions of VSI-Bench, we measure the attention from each geometry token to the visual tokens of each frame, averaged over heads and normalized over frames. Since all the geometry tokens attend more to the last frames, we divide the attention of each token to a frame by the average attention of all the geometry tokens to that frame.
\\
\noindent As shown in Fig.~\ref{fig:probe} (right), up to layer $10$ all the geometry tokens attend to the frames in the same way. From layer $17$, they divide the video among them: the first $48$ tokens follow the frame order, \eg, at layer $21$ tokens $1$--$8$ attend most to frames $11$--$14$, and tokens $33$--$48$ to frames $22$--$25$, while the remaining tokens attend to the first and last frames. This split fades at the last layer. Hence, instead of reading the same summary of the video, each geometry token reads a different part of it, and together they cover the whole video.

\section{Conclusion}
\label{sec:conclusions}
This work introduced \ours, a framework to enhance the video spatial reasoning skills of MLLMs via latent geometry compression. By treating dense geometry feature maps from a 3D encoder as a global target for reconstruction, \ours achieves state-of-the-art compute \vs performance trade-offs on VSI-Bench. Notably, \ours needs neither to run a 3D encoder at test time nor to generate long chains of thought, resulting in effective savings in test-time compute.

\section*{LLM Usage Statement}
We used LLMs, and in particular Claude Opus 5.5 via the Claude Code app, for assisting with the code implementation, as well as polishing and proofreading the manuscript.

{
    \small
    \bibliographystyle{ieeenat_fullname}
    \bibliography{main}

@String(PAMI = {IEEE Trans. Pattern Anal. Mach. Intell.})

@String(CVPR= {IEEE Conf. Comput. Vis. Pattern Recog.})

@String(ICCV= {Int. Conf. Comput. Vis.})

@String(ECCV= {Eur. Conf. Comput. Vis.})

@String(NIPS= {Adv. Neural Inform. Process. Syst.})

@String(ICLR = {Int. Conf. Learn. Represent.})

@string{ICML = {ICML}}

@String{TMLR = {TMLR}}

@String(PAMI  = {IEEE TPAMI})

@String(CVPR  = {CVPR})

@String(ICCV  = {ICCV})

@String(ECCV  = {ECCV})

@String(NIPS  = {NeurIPS})

@String(ICLR  = {ICLR})

@article{comanici2025gemini2_5,
  title={{Gemini 2.5: Pushing the Frontier with Advanced Reasoning, Multimodality, Long Context, and Next Generation Agentic Capabilities}},
  author={Comanici, Gheorghe and Bieber, Eric and Schaekermann, Mike and Pasupat, Ice and Sachdeva, Noveen and Dhillon, Inderjit and Blistein, Marcel and Ram, Ori and Zhang, Dan and Rosen, Evan and others},
  journal={arXiv preprint arXiv:2507.06261},
  year={2025}
}

@article{singh2025gpt5,
  title={{OpenAI GPT-5 System Card}},
  author={Singh, Aaditya and Fry, Adam and Perelman, Adam and Tart, Adam and Ganesh, Adi and El-Kishky, Ahmed and McLaughlin, Aidan and Low, Aiden and Ostrow, AJ and Ananthram, Akhila and others},
  journal={arXiv preprint arXiv:2601.03267},
  year={2026}
}

@article{li2024llavaonevision,
  title={{LLaVA-OneVision: Easy Visual Task Transfer}},
  author={Li, Bo and Zhang, Yuanhan and Guo, Dong and Zhang, Renrui and Li, Feng and Zhang, Hao and Zhang, Kaichen and Zhang, Peiyuan and Li, Yanwei and Liu, Ziwei and others},
  journal=TMLR,
  year={2025}
}

@article{bai2025qwen2,
  title={{Qwen2.5-VL Technical Report}},
  author={Bai, Shuai and Chen, Keqin and Liu, Xuejing and Wang, Jialin and Ge, Wenbin and Song, Sibo and Dang, Kai and Wang, Peng and Wang, Shijie and Tang, Jun and others},
  journal={arXiv preprint arXiv:2502.13923},
  year={2025}
}

@article{bai2025qwen3,
  title={{Qwen3-VL Technical Report}},
  author={Bai, Shuai and Cai, Yuxuan and Chen, Ruizhe and Chen, Keqin and Chen, Xionghui and Cheng, Zesen and Deng, Lianghao and Ding, Wei and Gao, Chang and Ge, Chunjiang and others},
  journal={arXiv preprint arXiv:2511.21631},
  year={2025}
}

@inproceedings{li2026spatialladder,
  title={{SpatialLadder: Progressive Training for Spatial Reasoning in Vision-Language Models}},
  author={Li, Hongxing and Li, Dingming and Wang, Zixuan and Yan, Yuchen and Wu, Hang and Zhang, Wenqi and Shen, Yongliang and Lu, Weiming and Xiao, Jun and Zhuang, Yueting},
  booktitle=ICLR,
  year={2026}
}

@inproceedings{wu2025spatial,
  title={{Spatial-MLLM: Boosting MLLM Capabilities in Visual-Based Spatial Intelligence}},
  author={Wu, Diankun and Liu, Fangfu and Hung, Yi-Hsin and Duan, Yueqi},
  booktitle=NIPS,
  year={2025}
}

@inproceedings{zheng2026learning,
  title={{Learning from Videos for 3D World: Enhancing MLLMs with 3D Vision Geometry Priors}},
  author={Zheng, Duo and Huang, Shijia and Li, Yanyang and Wang, Liwei},
  booktitle=NIPS,
  year={2025}
}

@inproceedings{zhang2026spatialstack,
  title={{SpatialStack: Layered Geometry-Language Fusion for 3D VLM Spatial Reasoning}},
  author={Zhang, Jian and Zhou, Shijie and Liu, Bangya and Kadambi, Achuta and Fan, Zhiwen},
  booktitle=CVPR,
  year={2026}
}

@inproceedings{fan2026vlm,
  title={{VLM-3R: Vision-Language Models Augmented with Instruction-Aligned 3D Reconstruction}},
  author={Fan, Zhiwen and Zhang, Jian and Li, Renjie and Zhang, Junge and Chen, Runjin and Hu, Hezhen and Wang, Kevin and Wang, Peihao and Qu, Huaizhi and Zhou, Shijie and others},
  booktitle=CVPR,
  year={2026}
}

@inproceedings{zhao2025spacemind,
  title={{SpaceMind: Camera-Guided Modality Fusion for Spatial Reasoning in Vision-Language Models}},
  author={Zhao, Ruosen and Zhang, Zhikang and Xu, Jialei and Chang, Jiahao and Chen, Dong and Li, Lingyun and Sun, Weijian and Wei, Zizhuang},
  booktitle=CVPR,
  year={2026}
}

@inproceedings{huang20253drs,
  title={{3DRS: MLLMs Need 3D-Aware Representation Supervision for Scene Understanding}},
  author={Huang, Xiaohu and Wu, Jingjing and Xie, Qunyi and Han, Kai},
  booktitle=NIPS,
  year={2025}
}

@inproceedings{yang2026cambrians,
  title={{Cambrian-S: Towards Spatial Supersensing in Video}},
  author={Yang, Shusheng and Yang, Jihan and Huang, Pinzhi and Brown, Ellis and Yang, Zihao and Yu, Yue and Tong, Shengbang and Zheng, Zihan and Xu, Yifan and Wang, Muhan and others},
  booktitle=ICLR,
  year={2026}
}

@inproceedings{yang2026visual,
  title={{Visual Spatial Tuning}},
  author={Yang, Rui and Zhu, Ziyu and Li, Yanwei and Huang, Jingjia and Yan, Shen and Zhou, Siyuan and Liu, Zhe and Li, Xiangtai and Li, Shuangye and Wang, Wenqian and others},
  booktitle=ECCV,
  year={2026}
}

@inproceedings{yang2026cambrianp,
  title={{Cambrian-P: Pose-Grounded Video Understanding}},
  author={Yang, Jihan and Zhao, Zifan and Pan, Xichen and Yang, Shusheng and Zhang, Junyi and Xu, Hu and Li, Shang-Wen and Xie, Saining},
  booktitle=ECCV,
  year={2026}
}

@inproceedings{li2026thinking,
  title={{Thinking with Geometry: Active Geometry Integration for Spatial Reasoning}},
  author={Li, Haoyuan and Cao, Qihang and Tang, Tao and Xiang, Kun and Guo, Zihan and Han, Jianhua and Bian, JiaWang and Xu, Hang and Liang, Xiaodan},
  booktitle=ICML,
  year={2026}
}

@article{wang2026learning,
  title={{Learning Geometric Representations from Videos for Spatial Intelligent Multimodal Large Language Models}},
  author={Wang, Haibo and Huang, Lifu},
  journal={arXiv preprint arXiv:2606.05833},
  year={2026}
}

@inproceedings{wu2026spatiolm,
  title={{SpatioLM: Towards General Physical Spatial Intelligence in Vision-Language Models}},
  author={Wu, Jing and Wu, Jianhua and Guan, Jiayi and Chen, Jiahong and Lu, Jinghui and Ye, Hangjun and Gao, Bingzhao and Chen, Long},
  booktitle=ICML,
  year={2026}
}

@article{wang2025internvl35,
  title={{InternVL3.5: Advancing Open-Source Multimodal Models in Versatility, Reasoning, and Efficiency}},
  author={Wang, Weiyun and Gao, Zhangwei and Gu, Lixin and Pu, Hengjun and Cui, Long and Wei, Xingguang and Liu, Zhaoyang and Jing, Linglin and Ye, Shenglong and Shao, Jie and others},
  journal={arXiv preprint arXiv:2508.18265},
  year={2025}
}

@inproceedings{liu2024improved,
  title={{Improved Baselines with Visual Instruction Tuning}},
  author={Liu, Haotian and Li, Chunyuan and Li, Yuheng and Lee, Yong Jae},
  booktitle=CVPR,
  year={2024},
}

@inproceedings{brown2020language,
  title={{Language Models Are Few-Shot Learners}},
  author={Brown, Tom and Mann, Benjamin and Ryder, Nick and Subbiah, Melanie and Kaplan, Jared D and Dhariwal, Prafulla and Neelakantan, Arvind and Shyam, Pranav and Sastry, Girish and Askell, Amanda and others},
  booktitle=NIPS,
  year={2020}
}

@article{grattafiori2024llama,
  title={{The Llama 3 Herd of Models}},
  author={Grattafiori, Aaron and Dubey, Abhimanyu and Jauhri, Abhinav and Pandey, Abhinav and Kadian, Abhishek and Al-Dahle, Ahmad and Letman, Aiesha and Mathur, Akhil and Schelten, Alan and Vaughan, Alex and others},
  journal={arXiv preprint arXiv:2407.21783},
  year={2024}
}

@article{bai2023qwen,
  title={{Qwen Technical Report}},
  author={Bai, Jinze and Bai, Shuai and Chu, Yunfei and Cui, Zeyu and Dang, Kai and Deng, Xiaodong and Fan, Yang and Ge, Wenbin and Han, Yu and Huang, Fei and others},
  journal={arXiv preprint arXiv:2309.16609},
  year={2023}
}

@article{team2024chameleon,
  title={{Chameleon: Mixed-Modal Early-Fusion Foundation Models}},
  author={{Chameleon Team}},
  journal={arXiv preprint arXiv:2405.09818},
  year={2024}
}

@article{wang2024emu3,
  title={{Multimodal Learning with Next-Token Prediction for Large Multimodal Models}},
  author={Wang, Xinlong and Zhang, Xiaosong and Luo, Zhengxiong and Sun, Quan and Cui, Yufeng and Wang, Jinsheng and Zhang, Fan and Wang, Yueze and Li, Zhen and Yu, Qiying and others},
  journal={Nature},
  year={2026}
}

@article{chen2025janus,
  title={{Janus-Pro: Unified Multimodal Understanding and Generation with Data and Model Scaling}},
  author={Chen, Xiaokang and Wu, Zhiyu and Liu, Xingchao and Pan, Zizheng and Liu, Wen and Xie, Zhenda and Yu, Xingkai and Ruan, Chong},
  journal={arXiv preprint arXiv:2501.17811},
  year={2025}
}

@article{tschannen2025siglip,
  title={{SigLIP 2: Multilingual Vision-Language Encoders with Improved Semantic Understanding, Localization, and Dense Features}},
  author={Tschannen, Michael and Gritsenko, Alexey and Wang, Xiao and Naeem, Muhammad Ferjad and Alabdulmohsin, Ibrahim and Parthasarathy, Nikhil and Evans, Talfan and Beyer, Lucas and Xia, Ye and Mustafa, Basil and others},
  journal={arXiv preprint arXiv:2502.14786},
  year={2025}
}

@article{simeoni2026dinov3,
  title={{DINOv3}},
  author={Sim{\'e}oni, Oriane and Vo, Huy V and Seitzer, Maximilian and Baldassarre, Federico and Oquab, Maxime and Jose, Cijo and Khalidov, Vasil and Szafraniec, Marc and Yi, Seung Eun and Ramamonjisoa, Micha{\"e}l and others},
  journal=TMLR,
  year={2026}
}

@inproceedings{fan2025scaling,
  title={{Scaling Language-Free Visual Representation Learning}},
  author={Fan, David and Tong, Shengbang and Zhu, Jiachen and Sinha, Koustuv and Liu, Zhuang and Chen, Xinlei and Rabbat, Michael and Ballas, Nicolas and LeCun, Yann and Bar, Amir and others},
  booktitle=ICCV,
  year={2025}
}

@inproceedings{tong2024eyes,
  title={{Eyes Wide Shut? Exploring the Visual Shortcomings of Multimodal LLMs}},
  author={Tong, Shengbang and Liu, Zhuang and Zhai, Yuexiang and Ma, Yi and LeCun, Yann and Xie, Saining},
  booktitle=CVPR,
  year={2024}
}

@inproceedings{tong2024cambrian,
  title={{Cambrian-1: A Fully Open, Vision-Centric Exploration of Multimodal LLMs}},
  author={Tong, Shengbang and Brown, Ellis and Wu, Penghao and Woo, Sanghyun and Middepogu, Manoj and Akula, Sai C and Yang, Jihan and Yang, Shusheng and Iyer, Adithya and Pan, Xichen and others},
  booktitle=NIPS,
  year={2024}
}

@inproceedings{fu2024blink,
  title={{BLINK: Multimodal Large Language Models Can See but Not Perceive}},
  author={Fu, Xingyu and Hu, Yushi and Li, Bangzheng and Feng, Yu and Wang, Haoyu and Lin, Xudong and Roth, Dan and Smith, Noah A and Ma, Wei-Chiu and Krishna, Ranjay},
  booktitle=ECCV,
  year={2024},
}

@inproceedings{yang2025thinking,
  title={{Thinking in Space: How Multimodal Large Language Models See, Remember and Recall Spaces}},
  author={Yang, Jihan and Yang, Shusheng and Gupta, Anjali W and Han, Rilyn and Fei-Fei, Li and Xie, Saining},
  booktitle=CVPR,
  year={2025},
}

@article{li2026viewspatial,
  title={{ViewSpatial-Bench: Evaluating Multi-perspective Spatial Localization in Vision-Language Models}},
  author={Li, Dingming and Li, Hongxing and Wang, Zixuan and Yan, Yuchen and Zhang, Hang and Chen, Siqi and Hou, Guiyang and Jiang, Shengpei and Zhang, Wenqi and Shen, Yongliang and others},
  journal={arXiv preprint arXiv:2505.21500},
  year={2025}
}

@inproceedings{jia2026omnispatial,
  title={{OmniSpatial: Towards Comprehensive Spatial Reasoning Benchmark for Vision Language Models}},
  author={Jia, Mengdi and Qi, Zekun and Zhang, Shaochen and Zhang, Wenyao and Yu, Xinqiang and He, Jiawei and Wang, He and Yi, Li},
  booktitle=ICLR,
  year={2026}
}

@inproceedings{wang2026mindcube,
  title={{MindCube: Spatial Mental Modeling from Limited Views}},
  author={Wang, Qineng and Yin, Baiqiao and Zhang, Pingyue and Zhang, Jianshu and Wang, Kangrui and Wang, Zihan and Zhang, Jieyu and Chandrasegaran, Keshigeyan and Liu, Han and Krishna, Ranjay and others},
  booktitle=ICLR,
  year={2026}
}

@inproceedings{lin2026beyond,
  title={{Beyond Single Expert: Harmonizing Diverse Visual Priors in MLLMs for Spatial Understanding}},
  author={Lin, Xiao and Huang, Xiaohu and Han, Kai},
  booktitle=NIPS,
  year={2026}
}

@inproceedings{wang2025vggt,
  title={{VGGT: Visual Geometry Grounded Transformer}},
  author={Wang, Jianyuan and Chen, Minghao and Karaev, Nikita and Vedaldi, Andrea and Rupprecht, Christian and Novotny, David},
  booktitle=CVPR,
  year={2025},
}

@inproceedings{wang2025continuous,
  title={{Continuous 3D Perception Model with Persistent State}},
  author={Wang, Qianqian and Zhang, Yifei and Holynski, Aleksander and Efros, Alexei A and Kanazawa, Angjoo},
  booktitle=CVPR,
  year={2025},
}

@inproceedings{lin2026da3,
  title={{Depth Anything 3: Recovering the Visual Space from Any Views}},
  author={Lin, Haotong and Chen, Sili and Liew, Junhao and Chen, Donny Y and Li, Zhenyu and Shi, Guang and Feng, Jiashi and Kang, Bingyi},
  booktitle=ICLR,
  year={2026}
}

@inproceedings{yang2026mmsi,
  title={{MMSI-Bench: A Benchmark for Multi-Image Spatial Intelligence}},
  author={Yang, Sihan and Xu, Runsen and Xie, Yiman and Yang, Sizhe and Li, Mo and Lin, Jingli and Zhu, Chenming and Chen, Xiaochen and Duan, Haodong and Yue, Xiangyu and others},
  booktitle=ICLR,
  year={2026}
}

@inproceedings{zhang2026flatland,
  title={{From Flatland to Space: Teaching Vision-Language Models to Perceive and Reason in 3D}},
  author={Zhang, Jiahui and Chen, Yurui and Xu, Yueming and Huang, Ze and Mei, Jilin and Chen, Chunhui and Zhou, Yanpeng and Yuan, Yu-Jie and Cai, Xinyue and Huang, Guowei and others},
  booktitle=NIPS,
  year={2025}
}

@inproceedings{elbanani2024probing,
  title={{Probing the 3D Awareness of Visual Foundation Models}},
  author={El Banani, Mohamed and Raj, Amit and Maninis, Kevis-Kokitsi and Kar, Abhishek and Li, Yuanzhen and Rubinstein, Michael and Sun, Deqing and Guibas, Leonidas and Johnson, Justin and Jampani, Varun},
  booktitle=CVPR,
  year={2024}
}

@inproceedings{yu2025repa,
  title={{Representation Alignment for Generation: Training Diffusion Transformers is Easier Than You Think}},
  author={Yu, Sihyun and Kwak, Sangkyung and Jang, Huiwon and Jeong, Jongheon and Huang, Jonathan and Shin, Jinwoo and Xie, Saining},
  booktitle=ICLR,
  year={2025}
}

@inproceedings{wu2026geometry,
  title={{Geometry Forcing: Marrying Video Diffusion and 3D Representation for Consistent World Modeling}},
  author={Wu, Haoyu and Wu, Diankun and He, Tianyu and Guo, Junliang and Ye, Yang and Duan, Yueqi and Bian, Jiang},
  booktitle=ICLR,
  year={2026}
}

@inproceedings{wang2025ross3d,
  title={{Ross3D: Reconstructive Visual Instruction Tuning with 3D-Awareness}},
  author={Wang, Haochen and Zhao, Yucheng and Wang, Tiancai and Fan, Haoqiang and Zhang, Xiangyu and Zhang, Zhaoxiang},
  booktitle=ICCV,
  year={2025}
}

@inproceedings{chen2024spatialvlm,
  title={{SpatialVLM: Endowing Vision-Language Models with Spatial Reasoning Capabilities}},
  author={Chen, Boyuan and Xu, Zhuo and Kirmani, Sean and Ichter, Brain and Sadigh, Dorsa and Guibas, Leonidas and Xia, Fei},
  booktitle=CVPR,
  year={2024}
}

@inproceedings{bigverdi2025perception,
  title={{Perception Tokens Enhance Visual Reasoning in Multimodal Language Models}},
  author={Bigverdi, Mahtab and Luo, Zelun and Hsieh, Cheng-Yu and Shen, Ethan and Chen, Dongping and Shapiro, Linda G and Krishna, Ranjay},
  booktitle=CVPR,
  year={2025},
}

@inproceedings{qin2026chain,
  title={{Chain-of-Visual-Thought: Teaching VLMs to See and Think Better with Continuous Visual Tokens}},
  author={Qin, Yiming and Wei, Bomin and Ge, Jiaxin and Kallidromitis, Konstantinos and Fu, Stephanie and Darrell, Trevor and Wang, XuDong},
  booktitle=ECCV,
  year={2026},
}

@inproceedings{vaswani2017attention,
  title={{Attention Is All You Need}},
  author={Vaswani, Ashish and Shazeer, Noam and Parmar, Niki and Uszkoreit, Jakob and Jones, Llion and Gomez, Aidan N and Kaiser, {\L}ukasz and Polosukhin, Illia},
  booktitle=NIPS,
  year={2017}
}

@article{oquab2023dinov2,
  title={{DINOv2: Learning Robust Visual Features without Supervision}},
  author={Oquab, Maxime and Darcet, Timoth{\'e}e and Moutakanni, Th{\'e}o and Vo, Huy and Szafraniec, Marc and Khalidov, Vasil and Fernandez, Pierre and Haziza, Daniel and Massa, Francisco and El-Nouby, Alaaeldin and others},
  journal=TMLR,
  year={2024}
}

@article{su2024roformer,
  title={{RoFormer: Enhanced Transformer with Rotary Position Embedding}},
  author={Su, Jianlin and Ahmed, Murtadha and Lu, Yu and Pan, Shengfeng and Bo, Wen and Liu, Yunfeng},
  journal={Neurocomputing},
  volume={568},
  year={2024}
}

@inproceedings{bratulic2026geometric,
  title={{On Geometric Understanding and Learned Priors in Feed-forward 3D Reconstruction Models}},
  author={Bratuli{\'c}, Jelena and Mittal, Sudhanshu and Brox, Thomas and Rupprecht, Christian},
  booktitle=ECCV,
  year={2026},
}

@inproceedings{nguyen2026multi,
  title={{Multi-View Relational Distillation for Spatial Reasoning with Vision-Language Models}},
  author={Nguyen, Kiet T and Shim, Hanbo and Kim, Jinwoo and Hong, Seunghoon},
  booktitle=NIPS,
  year={2026}
}

@inproceedings{yeh2026beyond,
  title={{Beyond 3D VQAs: Injecting 3D Spatial Priors into Vision-Language Models for Enhanced Geometric Reasoning}},
  author={Yeh, Chun-Hsiao and Qian, Shengyi and Wang, Manchen and Ma, Yi and Tighe, Joseph and Xiao, Fanyi},
  booktitle=CVPR,
  year={2026}
}

@article{yang2026mage,
  title={{Mage-VL: An Efficient Codec-Native Streaming Multimodal Foundation Model}},
  author={Yang, Senqiao and Zhang, Kaichen and Jia, Zhaoyang and Guo, Jinghao and Shen, Yifei and Zhang, Xinjie and Zhang, Xiaoyi and Wang, Haoqing and Li, Xiao and Zhang, Peng and others},
  journal={arXiv preprint arXiv:2607.24904},
  year={2026}
}

@inproceedings{chen2026think,
  title={{Think with 3D: Geometric Imagination Grounded Spatial Reasoning from Limited Views}},
  author={Chen, Zhangquan and Zhang, Manyuan and Yu, Xinlei and Luo, Xufang and Sun, Mingze and Pan, Zihao and An, Xiang and Feng, Yan and Pei, Peng and Cai, Xunliang and others},
  booktitle=CVPR,
  year={2026}
}

@article{brown2026benchmark,
  title={{Benchmark Designers Should ``Train on the Test Set'' to Expose Exploitable Non-Visual Shortcuts}},
  author={Brown, Ellis and Yang, Jihan and Yang, Shusheng and Fergus, Rob and Xie, Saining},
  journal={arXiv preprint arXiv:2511.04655},
  year={2025}
}

@inproceedings{assran2023self,
  title={{Self-Supervised Learning from Images with a Joint-Embedding Predictive Architecture}},
  author={Assran, Mahmoud and Duval, Quentin and Misra, Ishan and Bojanowski, Piotr and Vincent, Pascal and Rabbat, Michael and LeCun, Yann and Ballas, Nicolas},
  booktitle=CVPR,
  year={2023}
}

@inproceedings{xie2022simmim,
  title={{SimMIM: A Simple Framework for Masked Image Modeling}},
  author={Xie, Zhenda and Zhang, Zheng and Cao, Yue and Lin, Yutong and Bao, Jianmin and Yao, Zhuliang and Dai, Qi and Hu, Han},
  booktitle=CVPR,
  year={2022}
}

@inproceedings{yu2024image,
  title={{An Image is Worth 32 Tokens
for Reconstruction and Generation}},
  author={Yu, Qihang and Weber, Mark and Deng, Xueqing and Shen, Xiaohui and Cremers, Daniel and Chen, Liang-Chieh},
  booktitle=NIPS,
  year={2024}
}

@article{umeyama1991least,
  title={{Least-Squares Estimation of Transformation Parameters Between Two Point Patterns}},
  author={Umeyama, Shinji},
  journal=PAMI,
  volume={13},
  number={4},
  year={1991}
}
}

\clearpage
\maketitlesupplementary
\appendix
\begin{table*}[!t]
\caption{Ablation studies and other experiments on VSI-Bench. We also report the average accuracy on VSI-Debiased. \colorbox{OurColor}{Orange} rows correspond to the proposed \ours. $\dagger$ indicates that a model is trained on the same data as \ours.}
\label{tab:supp_ablation}
\vspace{-0.2cm}
\centering
\resizebox{\linewidth}{!}{%
        \begin{tabular}{ l | c | c c c c | c c c c | c }
        \toprule

        & \multicolumn{9}{c|}{\textbf{VSI-Bench}}
        & \multirow{3}{*}{\begin{tabular}{@{}c@{}}\textbf{VSI}\\\textbf{Debiased}\end{tabular}}
        \\

        \cmidrule(lr){2-10} 

        & \multirow{2}{*}{\textbf{Avg.}} 
        & \multicolumn{4}{c|}{\cellcolor{orange!10}\textbf{Numerical Answer}} 
        & \multicolumn{4}{c|}{\cellcolor{yellow!10}\textbf{Multiple-Choice Answer}} 
        & 
        \\

        \cmidrule(lr){3-6} \cmidrule(lr){7-10} 

        &
        &\textit{Obj. Count}
        &\textit{Abs. Dist}
        &\textit{Obj. Size}
        &\textit{Room Size}
        &\textit{Rel. Dis}
        &\textit{Rel. Dir}
        &\textit{Route Plan}
        &\textit{Appr. Order}
        &
        \\

        \midrule

        Qwen3-VL-2B$^{\dagger}$~\cite{bai2025qwen3}
        & 69.5 & 71.4 & 54.6 & 77.1 & 73.0 & 70.3 & 80.2 & 43.8 & 85.4 & 64.3 \\
        \rowcolor{LightGray}
        $+$ VGGT~\cite{wang2025vggt}
        & 72.2 & 72.0 & 62.4 & 77.4 & 74.0 & 71.3 & 89.1 & 46.4 & 84.6 & 66.7 \\

        \midrule
        \rowcolor{MidRow}
        \multicolumn{11}{l}{\textit{Number of Transformer Blocks in the Geometry Predictor $\gpred$}} \\
        $B=1$
        & 69.9 & 69.6 & 56.6 & 77.0 & 73.7 & 72.0 & 81.5 & 46.4 & 82.7 & 63.2 \\
        \rowcolor{OurColor}
        $\mathbf{B=4}$
        & 71.6 & 70.3 & 56.1 & 77.8 & 73.4 & 72.3 & 85.2 & 49.5 & 88.2 & 66.1 \\
        $B=8$
        & 70.9 & 71.2 & 54.4 & 77.5 & 75.7 & 72.3 & 84.5 & 45.4 & 86.2 & 63.9 \\

        \midrule
        \rowcolor{MidRow}
        \multicolumn{11}{l}{\textit{Position of the Geometry Tokens}} \\
        Before the Question
        & 71.0 & 72.1 & 56.0 & 77.2 & 75.2 & 70.8 & 80.6 & 51.5 & 84.1 & 65.0 \\
        \rowcolor{OurColor}
        \textbf{After the Question}
        & 71.6 & 70.3 & 56.1 & 77.8 & 73.4 & 72.3 & 85.2 & 49.5 & 88.2 & 66.1 \\    

        \midrule
        \rowcolor{MidRow}
        \multicolumn{11}{l}{\textit{Normalization of VGGT Features}} \\
        Raw Features
        & 70.0 & 70.8 & 56.9 & 77.2 & 74.5 & 71.5 & 75.1 & 47.9 & 85.6 & 63.9 \\
        \rowcolor{OurColor}
        \textbf{Channel-Wise Standardization}
        & 71.6 & 70.3 & 56.1 & 77.8 & 73.4 & 72.3 & 85.2 & 49.5 & 88.2 & 66.1 \\      

        \midrule
        \rowcolor{MidRow}
        \multicolumn{11}{l}{\textit{Effect of Data Augmentation}} \\
        w/o Data Augmentation
        & 71.0 & 71.8 & 55.8 & 77.5 & 74.8 & 71.7 & 83.7 & 47.4 & 85.3 & 65.7 \\
        \rowcolor{OurColor}
        \textbf{w/ Data Augmentation}
        & 71.6 & 70.3 & 56.1 & 77.8 & 73.4 & 72.3 & 85.2 & 49.5 & 88.2 & 66.1 \\     

        \midrule
        \rowcolor{MidRow}
        \multicolumn{11}{l}{\textit{Different Seeds}} \\
        Qwen3-VL-2B$^{\dagger}$~\cite{bai2025qwen3}
        & 69.3 \scriptsize$\pm0.2$ & 71.4 \scriptsize$\pm1.4$ & 54.8 \scriptsize$\pm0.2$ & 76.9 \scriptsize$\pm0.3$ & 71.6 \scriptsize$\pm1.2$ & 70.6 \scriptsize$\pm0.2$ & 80.5 \scriptsize$\pm0.4$ & 45.0 \scriptsize$\pm1.3$ & 83.8 \scriptsize$\pm1.6$ & 63.5 \scriptsize$\pm0.8$ \\
        \rowcolor{OurColor}
        \textbf{\ours (Ours)}
        & 71.5 \scriptsize$\pm0.2$ & 71.8 \scriptsize$\pm1.4$ & 55.9 \scriptsize$\pm0.2$ & 77.4 \scriptsize$\pm0.4$ & 73.9 \scriptsize$\pm0.4$ & 71.5 \scriptsize$\pm1.2$ & 84.6 \scriptsize$\pm0.5$ & 49.1 \scriptsize$\pm1.1$ & 87.4 \scriptsize$\pm0.9$ & 66.0 \scriptsize$\pm0.4$ \\
        
        \bottomrule
    \end{tabular}
}
\end{table*}

\section{Additional Details}

\subsection{Additional Implementation Details}
\label{sec:supp_imp_detail}

\tit{Training Details} During training, we keep the vision encoder of each MLLM frozen, while updating the parameters of the LLM backbone and the vision-language projector with a learning rate of $10^{-5}$. The geometry tokens and the geometry predictor are trained with a higher learning rate of $10^{-4}$. The total batch size per optimization step is set to 128. All models are trained for a single epoch on 8 NVIDIA A100 GPUs, which takes 30 hours for the small-scale models, and 48 hours for the larger Qwen3-VL-8B~\cite{bai2025qwen3}.

\tit{VGGT Targets} For efficiency, we pre-compute the target features offline, avoiding the VGGT forward pass at training time. VGGT processes each frame resized to the pixel area at which the MLLM produces 128 tokens per frame (about $364\times364$ pixels for a square frame). At this resolution VGGT produces roughly 670 tokens per frame. To limit storage, we bilinearly interpolate the feature map of each frame onto the token grid of the MLLM, matching its budget of 128 tokens per frame.

\tit{Data Augmentation} Following prior works~\cite{wang2026learning,li2026thinking}, our training mixture combines VSI-590K~\cite{yang2026cambrians} and the VSI split of VLM-3R~\cite{fan2026vlm}, totaling 798k question-answer pairs. However, the video questions come from only 6{,}077 unique videos, so each video is seen by the model about 96 times on average, and up to almost a thousand times. Since the geometry of a scene depends on neither the question nor the answer, a billion-scale MLLM can memorize the geometric cues of each video instead of inferring them from the visual input. To prevent this, we adopt a simplified form of the random-jitter frame sampling of Cambrian-P~\cite{yang2026cambrianp}, which perturbs each uniformly sampled frame index by a small random offset while preserving the temporal order. Since our targets are computed offline, unconstrained jittering would require running VGGT on every frame of every video. Instead, we restrict it to a fixed grid of 128 frames per video \footnote{VGGT thus processes more frames than the MLLM. For a fair comparison, Mage-ViT~\cite{yang2026mage} was also run at 128 frames in the experiment of Table~\ref{tab:ablation}.}, so that VGGT runs only once per video, on these 128 frames. Each time a sample is loaded, every frame is shifted by a random offset of up to $1\%$ of the clip length and then snapped to the nearest grid frame, so the model almost never sees the same set of frames of a video twice. During training, we sample a total of 32 frames per video. Note that all the ablation studies in Table~\ref{tab:ablation} refer to models trained with the same data augmentation setting.

\subsection{Additional Experimental Details}
\label{sec:supp_exp_detail}

\tit{VSI-Bench Evaluation}
The VSI-Bench scores of the \textit{Spatial Intelligent Models} in Table~\ref{tab:vsi} are reported according to the published numbers. The \textit{Open-sourced General Models} are evaluated with our settings, that is 32 frames uniformly sampled, with a maximum resolution budget of 128 tokens per frame. The computational analysis in terms of average TFLOPs and latency per query is run with the official implementation of each released model, evaluated at its specific budget in terms of number of frames and spatial resolution.

\tit{Out-of-Domain Evaluation} All the results in Table~\ref{tab:ood} are obtained with the official implementation of each model, along with its own image resolution budget.

\tit{Geometry Probing Experiment}
In Fig.~\ref{fig:probe} (left), we probe the zero-shot Qwen3-VL-2B~\cite{bai2025qwen3}, which is the reference for the error reductions, together with Qwen3-VL-2B$^{\dagger}$, \ie the same model fine-tuned on our training mixture, the Local Distill. variant of Table~\ref{tab:ablation}, and \ours-2B. Each model is frozen and run once per video in the evaluation setting of Table~\ref{tab:vsi}, and we extract the last-layer hidden states of the visual tokens. To probe $\gpred$, we append the geometry tokens after the generation prompt, as at inference, and resample the predicted VGGT features onto the visual token grid.

\noindent\textit{\textbf{Training Protocol.}} We train two probes, each being a two-layer MLP with $1{,}024$ hidden units. The first one, the pose probe, takes the average of the visual tokens of each frame and regresses the camera pose of that frame, expressed as its camera centre and its flattened rotation matrix (\ie, 12 scalars). The second one, the point probe, maps each visual token to the world coordinates of the scene points it covers. Both targets are extracted with VGGT: world coordinates are obtained by unprojecting the depth map of each frame with its camera parameters, and the target of each visual token is the average of the world coordinates of all the pixels covered by that token. Both MLPs are trained from scratch for each model with a mean squared error loss, using AdamW with a learning rate of $3\times10^{-4}$ and a weight decay of 0.05. The training data are 1{,}000 videos from VSI-590K~\cite{yang2026cambrians}: 900 of them are used to fit the probes and the remaining 100 to select the checkpoint with the lowest validation loss. To limit memory, the point probe is trained on a fixed random subset of 1{,}024 tokens per video, with the same indices for every model. All probes see the same videos, targets, and random seed, so that differences in error come only from the probed features.

\noindent\textit{\textbf{Evaluation Metrics.}} We test on the 288 videos of VSI-Bench. Since VGGT reconstructs each video only up to a similarity transform, we follow Cambrian-P~\cite{yang2026cambrianp} and, for each video, align the predicted camera centres to the VGGT ones with the Umeyama algorithm~\cite{umeyama1991least}. The absolute trajectory error (ATE) is the RMSE between aligned and reference camera centres. For world coordinates, predictions and references share the first-camera frame of VGGT, so we compute the RMSE of the Euclidean distance over all the visual tokens of a video without alignment. Both errors are averaged over the test videos, and Fig.~\ref{fig:probe} reports their reduction $(E_0-E)/E_0$ with respect to the error $E_0$ of the zero-shot Qwen3-VL-2B.

\section{Additional Experiments}

\begin{table*}[t]
\caption{Results with different MLLMs on out-of-domain spatial benchmarks. $\dagger$ indicates a model fine-tuned on the same data as \ours.}
\label{tab:supp_ood}
\vspace{-0.2cm}
\centering
\resizebox{\linewidth}{!}{
    \begin{tabular}{l | c | c c c c c c c c}
         \toprule
         \textbf{Model}
         & \textbf{Avg.}
         & \textbf{SPBench} & \textbf{ViewSpatial} & \textbf{BLINK} & \textbf{CV-Bench} & \textbf{SPAR-Bench} & \textbf{OmniSpatial} & \textbf{MindCube} & \textbf{MMSI-Bench} \\

         \midrule
         Qwen2.5-VL-3B$^\dagger$~\cite{bai2025qwen2}
         & 41.5 & 61.7 & 40.9 & 39.9 & 67.2 & 31.4 & 33.8 & 30.3 & 27.0 \\
         \rowcolor{OurColor}
         + \textbf{\ours (Ours)}
         & \textbf{43.0} & \textbf{62.2} & \textbf{41.1} & \textbf{40.5} & \textbf{68.5} & \textbf{33.0} & \textbf{39.9} & \textbf{31.0} & \textbf{27.6} \\

         \midrule
         InternVL-3.5-2B$^\dagger$~\cite{wang2025internvl35}
         & 44.0 & 60.6 & 43.5 & 40.9 & \textbf{71.0} & 32.6 & 41.7 & \textbf{37.0} & 24.8 \\
         \rowcolor{OurColor}
         + \textbf{\ours (Ours)}
         & \textbf{45.4} & \textbf{65.5} & \textbf{45.7} & \textbf{43.7} & 70.9 & \textbf{33.3} & \textbf{42.3} & 36.5 & \textbf{25.0} \\

         \midrule
         Qwen3-VL-2B$^\dagger$~\cite{bai2025qwen3}
         & 44.8 & 66.8 & \textbf{41.4} & 42.0 & 73.2 & 33.8 & 39.8 & 36.7 & 25.1 \\
         \rowcolor{OurColor}
         + \textbf{\ours (Ours)}
         & \textbf{45.9} & \textbf{67.1} & 40.6 & \textbf{44.8} & \textbf{73.3} & \textbf{34.1} & \textbf{40.3} & \textbf{40.9} & \textbf{26.3} \\

         \midrule
         Qwen3-VL-8B$^\dagger$~\cite{bai2025qwen3}
         & 46.3 & 68.1 & \textbf{38.9} & 45.6 & 74.9 & 33.7 & 43.1 & 40.5 & 25.3 \\
         \rowcolor{OurColor}
         + \textbf{\ours (Ours)}
         & \textbf{47.7} & \textbf{68.7} & 38.7 & \textbf{48.3} & \textbf{75.4} & \textbf{35.2} & \textbf{45.3} & \textbf{42.3} & \textbf{27.8} \\         

         \bottomrule
    \end{tabular}
}
\end{table*}

\begin{table*}[t]
\caption{Comparison on VSI-Bench against GeoVR. All methods use Qwen3-VL-2B as the MLLM backbone. $^*$ indicates our reproduction.}
\label{tab:vsi_geovr}
\vspace{-0.2cm}
    \centering
    \resizebox{\linewidth}{!}{
    \begin{tabular}{ l | c | c | c | c c c c | c c c c }
        \toprule

        \multirow{2}{*}{\textbf{Model}}
        & \multirow{2}{*}{\textbf{TFLOPs}} 
        & \multirow{2}{*}{\shortstack{\textbf{Latency}\\\textbf{(ms)}}}
        & \multirow{2}{*}{\textbf{Avg.}} 
        & \multicolumn{4}{c|}{\cellcolor{orange!10}\textbf{Numerical Answer}} 
        & \multicolumn{4}{c}{\cellcolor{yellow!10}\textbf{Multiple-Choice Answer}} 
        \\

         \cmidrule(lr){5-8} \cmidrule(lr){9-12} 

         &
         &
         &
         &\rotatebox{0}{\textit{Obj. Count}} 
         &\rotatebox{0}{\textit{Abs. Dist}} 
         &\rotatebox{0}{\textit{Obj. Size}} 
         &\rotatebox{0}{\textit{Room Size}} 
         &\rotatebox{0}{\textit{Rel. Dis}}  
         &\rotatebox{0}{\textit{Rel. Dir}} 
         &\rotatebox{0}{\textit{Route Plan}} 
         &\rotatebox{0}{\textit{Appr. Order}}
         \\

        \midrule

        Qwen3-VL-2B$\dagger$~\cite{bai2025qwen3}
        & \textbf{26.1} & \textbf{279.3} & 69.5 & 71.4 & 54.6 & 77.1 & 73.0 & 70.3 & 80.2 & 43.8 & 85.4 \\

        GeoVR-2B~\cite{wang2026learning}
        & 206.0 & 1976.5 & 69.1 & 67.7 & 54.5 & 73.9 & 72.3 & 71.3 & 80.7 & 45.9 & 86.7 \\

        GeoVR-2B$^*$
        & 26.2 & 279.5 & 69.0 & \textbf{71.9} & 54.7 & 77.4 & \textbf{73.5} & 69.0 & 77.0 & 45.9 & 82.5 \\

        \rowcolor{OurColor}
        \textbf{\ours-2B (Ours)}
        & 26.7 & 282.1 & \textbf{71.6} & 70.3 & \textbf{56.1} & \textbf{77.8} & 73.4 & \textbf{72.3} & \textbf{85.2} & \textbf{49.5} & \textbf{88.2} \\
        
        \bottomrule
    \end{tabular}
}
\end{table*}

\subsection{Additional Ablation Studies}
\label{sec:supp_abl}
In Table~\ref{tab:supp_ablation}, we extend the ablation studies discussed in Section~\ref{sec:ablation}, using the same Qwen3-VL-2B~\cite{bai2025qwen3} backbone.

\tit{Size of the Geometry Predictor} We find that implementing the geometry predictor $\gpred$ with a single transformer block, \ie $B=1$, is ineffective, as it sharply drops VSI-Debiased by 1.1 points below the baseline. Adding depth to the predictor is beneficial~\cite{assran2023self}, as scaling to 4 blocks significantly improves performance. However, we note that 8 blocks is too much: while still competitive on VSI-Bench, VSI-Debiased regresses from 66.1 to 63.9. This may suggest a similar conclusion to the trend observed while scaling the number of geometry tokens (see Figure~\ref{fig:ablation_k}, left), although for a different reason: the MLLM backbone has less incentive in learning a compressed geometry code if either 1) the compression bottleneck is relaxed by overly increasing the number of tokens, or 2) the predictor has excessive capacity.

\tit{Position of the Geometry Tokens} By default, we place the geometry tokens at the beginning of the \texttt{<ASSISTANT>} turn, meaning that these tokens can also attend to the user query. Given that VGGT targets do not depend upon any question, but only on the input scene, we discuss this choice by moving the geometry tokens \textit{before} the question, so that they can still attend to all frames, while staying query-independent. While this new placement still outperforms the baseline by $+1.5$ on average, having the geometry tokens \textit{after} the question is the better option. However, we observe different patterns in the sub-tasks breakdown. For instance, the edge on \textit{Relative Direction} questions almost vanishes when the geometry tokens come before the question, and so as for \textit{Relative Distance} and \textit{Appearance Order}. Conversely, \textit{Room Size} estimation benefits from having the tokens placed before the question. Furthermore, conditioning the geometry tokens on the question also demonstrates a neat advantage on VSI-Debiased ($+1.1$).

\tit{Normalization of VGGT Features} During training, we standardize each channel of the VGGT target $\geotgt = [\mathbf{f}_1, \dots, \mathbf{f}_N] \in \mathbb{R}^{N \times C}$ over the $N$ tokens of the sample, \ie over all its frames jointly. Denoting by $f_{n,c}$ the $c$-th channel of the $n$-th target token, we first compute the mean and the standard deviation of each channel as
\begin{align}
    \mu_c &= \frac{1}{N} \sum_{n=1}^{N} f_{n,c}, \\
    \sigma_c &= \sqrt{\frac{1}{N} \sum_{n=1}^{N} \left( f_{n,c} - \mu_c \right)^2}.
\end{align}
Then, we normalize each target feature as
\begin{equation}
    \bar{f}_{n,c} = \frac{f_{n,c} - \mu_c}{\sigma_c + \epsilon},
    \label{eq:supp_target_norm}
\end{equation}
with $\epsilon = 10^{-6}$, and use $\bar{\mathbf{f}}_n = [\bar{f}_{n,1}, \dots, \bar{f}_{n,C}]$ in place of $\mathbf{f}_n$ in \cref{eq:geo}. The statistics are recomputed for every sample, are not shared across samples, and involve no learnable parameters. This operation ensures that the reconstruction loss is not dominated by a few massive activations in the feature maps of VGGT, and its effect is crucial: reconstructing the raw, unnormalized features drops \textit{Relative Direction} by 10.1 points, and VSI-Debiased stays below the baseline level. We clarify that this normalization has been applied in all experiments where the training objective involves predicting VGGT features.

\tit{Effect of Data Augmentation} We discuss the application of the frame jittering data augmentation illustrated in Section~\ref{sec:supp_imp_detail}. Table~\ref{tab:supp_ablation} confirms the importance of this choice, as without data augmentation the geometry reconstruction objective is less effective. We credit data augmentation to discourage the model from memorizing the geometry features target when the same video is repeatedly seen hundreds of times during training. This observation is in line with the experimental results from Cambrian-P~\cite{yang2026cambrianp}.

\tit{Results with Different Seeds} We repeat the comparison between \ours and the baseline model trained on the same data with different random seeds (42, 1024, 4096), confirming that the gains survive training noise.

\subsection{Additional Out-of-Domain Results}
\label{sec:supp_ood}

In Table~\ref{tab:supp_ood}, we evaluate \ours on different MLLM backbones on the out-of-domain benchmarks of Table~\ref{tab:ood}. Each of them is compared with the same backbone fine-tuned on our training mixture without \ours. We remind that our training dataset has been generated by a specific annotation pipeline targeting the task categories of VSI-Bench~\cite{yang2026cambrians,fan2026vlm}, and mostly comprises video data. Conversely, the following benchmarks involve single- and multi-image questions, often related to assess different spatial understanding skills. We observe a positive trend favoring \ours over standard fine-tuning, suggesting that the geometry tokens can make the MLLM more robust to different types of spatial queries.

\begin{figure}[t]
\centering
\includegraphics[width=0.99\linewidth]{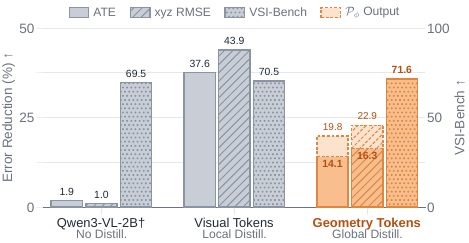}
\caption{Probing geometry from the visual hidden states, as error reduction from the original Qwen3-VL-2B on camera poses (ATE) and world coordinates (xyz RMSE). Differently from Figure~\ref{fig:probe}, Depth Anything 3~\cite{lin2026da3} is used as the source of ground-truth.}
\label{fig:probe_da3}
\vspace{-0.5cm}
\end{figure}

\subsection{Additional Comparison with GeoVR}
Table~\ref{tab:vsi} reports the average TFLOPs and latency per VSI-Bench query using the official spatial and temporal resolution of each model, to reflect the amount of compute required to produce the reported results. As GeoVR-2B~\cite{wang2026learning} is a 3D encoder-free method trained on our same dataset, and uses the same Qwen3-VL-2B~\cite{bai2025qwen3} backbone, we reproduce it and train it at our same budget of 32 frames per video, and 128 maximum tokens per frame (roughly equivalent to a $364\times364$ pixels frame, under a square aspect ratio). We highlight that, although the training resolution is the same and all the geometric targets were pre-computed offline, training GeoVR-2B takes twice as long as \ours-2B (60 \vs 30 hours) -- most time is spent in loading the dense, multi-layer feature maps from VGGT, and in running the costly depth reconstruction head. For this reason, we cannot afford to reproduce GeoVR at its original resolution of 300 tokens per frame. According to Table~\ref{tab:vsi_geovr}, our reproduction (marked with a $^*$ sign) differs from the original in many VSI sub-tasks, although the average score trails by just $-0.1$, and comes at a fraction of the compute. Notably, both GeoVR models fall below the simple Qwen3 baseline trained on the same data. A possible reason is that the 6k unique videos present in the VSI-590K~\cite{yang2026cambrians} and VLM-3R~\cite{fan2026vlm} are not enough to learn explicit geometric properties such as camera poses, depth maps, and metric scale. We recognize that this conflicts against the ablation studies presented in GeoVR~\cite{wang2026learning}, showing substantial gains from the combination of different geometry reconstruction losses. However, we highlight two important confounding elements in their study, that are instead removed in our experiments: 1) their ablations are run on a fraction of the final training dataset, and 2) they train at \textbf{8} frames per video in their ablations, while the final model is trained at \textbf{32} frames. This pattern can be observed also in another concurrent work~\cite{li2026thinking}. We believe that geometry reconstruction objectives benefit MLLMs when trained in a constrained setting (\eg, smaller training datasets and lower temporal resolution), but the gap can vanish when the baseline model is trained on matched data and temporal resolution. For this reason, our experiments are run on the full dataset, using the same temporal resolution as the proposed method.

\subsection{Geometry Probing with Depth Anything 3}
Figure~\ref{fig:probe} (left) shows the results of probing with small MLP networks the last layer hidden states of the visual tokens output by Qwen3-VL-2B~\cite{bai2025qwen3} for recovering local geometric properties, such as the camera pose of each frame and the world coordinates of each token. As the reference values were extracted by VGGT, we recognize a possible circular dependency, in that VGGT itself was employed as the geometry teacher during training. Thus, we repeat the experiment, following the same protocol as detailed in Section~\ref{sec:supp_exp_detail}, but using Depth Anything 3 (DA3~\cite{lin2026da3}) as the source of ground-truth geometric quantities. As can be observed from Figure~\ref{fig:probe_da3}, the conclusion barely changes: fine-tuning on spatial VQA data alone does not improve local geometry, while distilling VGGT features locally on each token achieves the highest error reduction, although it scores below \ours-2B on video spatial understanding.

\begin{table}[t]
    \centering
    \small
    \setlength{\tabcolsep}{5pt}
    \newcommand{\cost}[1]{\textcolor{gray}{\footnotesize #1}}
    \caption{VSI-Bench and VSI-Debiased accuracy and TFLOPs per query as the number of input frames grows. All models are trained at 32 frames. \textbf{Bold} highlights the highest VQA score in each row. $^\dagger$ indicates a model trained on the same data as \ours.}
    \vspace{-0.2cm}
    \resizebox{\linewidth}{!}{
    \begin{tabular}{llcccc}
        \toprule
        \multirow{2}{*}{Model} & \multirow{2}{*}{Benchmark} & \multicolumn{4}{c}{\# Frames} \\
        \cmidrule(lr){3-6}
        & & 16 & \underline{32} & 64 & 96 \\
        \midrule
        \multirow{3}{*}{Qwen3-VL-2B$^\dagger$~\cite{bai2025qwen3}} & VSI          &  67.2 & 69.5 & 70.9 & \textbf{71.0} \\
                                     & VSI-Debiased & 61.2 & 64.3 & 65.6 & \textbf{65.9} \\
                                     & \cost{TFLOPs} & \cost{12.3} & \cost{26.1} & \cost{59.4} & \cost{100.1} \\
        \midrule
        \multirow{3}{*}{\textbf{\ours-2B (Ours)}}    & VSI          & 68.0 & 71.6 & 72.4 & \textbf{72.5} \\
                                     & VSI-Debiased & 61.7 & 66.1 & \textbf{67.0} & 66.7 \\
                                     & \cost{TFLOPs} & \cost{12.8} & \cost{26.7} & \cost{60.2} & \cost{101.1} \\
        \midrule
        \multirow{3}{*}{Qwen3-VL-8B$^\dagger$~\cite{bai2025qwen3}} & VSI          & 67.6 & 71.2 & \textbf{72.6} & 71.7 \\
                                     & VSI-Debiased & 61.3 & 65.6 & \textbf{66.9} & 65.3 \\
                                     & \cost{TFLOPs} & \cost{39.4} & \cost{82.0} & \cost{181.6} & \cost{300.5} \\
        \midrule
        \multirow{3}{*}{\textbf{\ours-8B (Ours)}}    & VSI          & 69.1 & 73.2 & 73.7 & \textbf{73.8} \\
                                     & VSI-Debiased & 62.8 & 67.9 & 68.2 & \textbf{68.3} \\
                                     & \cost{TFLOPs} & \cost{41.6} & \cost{84.5} & \cost{184.7} & \cost{304.0} \\
        \bottomrule
    \end{tabular}
    }
    \label{tab:frames}
\end{table}

\subsection{Analysis on the Number of Frames}
We present in Table~\ref{tab:frames} the effect of varying the number of frames (uniformly sampled) on video spatial understanding performance, measured through the accuracy on VSI-Bench~\cite{yang2025thinking} and VSI-Debiased~\cite{brown2026benchmark}. All models are trained on the same data at 32 frames per video. Reducing the input to 16 frames degrades all models by 2--5 points, while moving from 32 to 64 frames benefits all models, although it more than doubles the average TFLOPs per query. Going further to 96 frames yields diminishing returns: Qwen3-VL-2B$^\dagger$, \ours-2B, and \ours-8B saturate, with variations within $\pm0.3$ points, whereas Qwen3-VL-8B$^\dagger$ regresses on both VQA benchmarks ($-0.9$ and $-1.6$ points). \ours outperforms its baseline at every frame budget, although we recognize that the gap shrinks between 32 and 64 frames. We note that the number of geometry tokens $K$ in \ours has been selected upon results at 32 frames, and stays constant at $K=128$ tokens in all the experiments of Table~\ref{tab:frames}. We posit that $K$ may be adjusted for superior performance in case the compute budget allows training with more frames.

\section{Limitations} \ours presents an effective framework to improve video spatial understanding in MLLMs. However, we recognize that some aspects deserve further investigation. First, due to our computational budget, all models are trained with 32 frames per video, and the number of geometry tokens $K$ is selected under this setting. Since the compression ratio $N/K$ grows with the length of the input video, a fixed budget of 128 tokens is unlikely to be optimal when more frames are processed. Training with a dynamic number of frames, or at higher temporal resolution, possibly scaling $K$ with the length of the video, is a promising direction. Second, \ours relies on VGGT~\cite{wang2025vggt} as the geometry teacher, which is mostly trained on static scenes. Therefore, we expect \ours to be less effective in dynamic environments. Addressing this could entail switching to geometry teachers designed for spatio-temporal scene reconstruction, and including dynamic scenes in the training data. Finally, we would like to extend our training mixture with robotic manipulation data, to test whether the stronger 3D perception of \ours transfers to embodied tasks.

\end{document}